\documentclass[letterpaper]{article}
\usepackage[preprint]{aaai2027}

\usepackage[hyphens]{url}
\usepackage{graphicx}
\usepackage{amsmath,amssymb}
\usepackage{amsthm}
\usepackage{multirow}
\newtheorem{theorem}{Theorem}
\newtheorem{remark}{Remark}
\newtheorem{proposition}{Proposition}
\newtheorem{lemma}{Lemma}
\newtheorem{corollary}{Corollary}
\newtheorem{assumption}{Assumption}
\usepackage[capitalise,noabbrev]{cleveref}
\crefname{assumption}{Assumption}{Assumptions}
\AddToHook{env/theorem/begin}{\crefalias{section}{theorem}}
\AddToHook{env/proposition/begin}{\crefalias{section}{proposition}}
\AddToHook{env/lemma/begin}{\crefalias{section}{lemma}}
\AddToHook{env/corollary/begin}{\crefalias{section}{corollary}}
\AddToHook{env/assumption/begin}{\crefalias{section}{assumption}}
\AddToHook{env/remark/begin}{\crefalias{section}{remark}}
\usepackage{natbib}
\usepackage{caption}
\usepackage{booktabs}
\usepackage{adjustbox}

\title{Turning Sampling Uncertainty into Risk Guarantees for MLLM-Based Video Temporal Grounding}
\author {
    Ao Li\textsuperscript{\rm 1},
    Yongxin Ge\textsuperscript{\rm 1}\corresponding,
    Huijun Liu\textsuperscript{\rm 2},
    Shuanghong Huang\textsuperscript{\rm 3},
    Heng Zhao\textsuperscript{\rm 4},
    Joey Tianyi Zhou\textsuperscript{\rm 4,\rm 5}
}
\affiliations {
    \textsuperscript{\rm 1}School of Big Data and Software Engineering, Chongqing University, Chongqing, China\\
    \textsuperscript{\rm 2}College of Computer Science, Chongqing University, Chongqing, China\\
    \textsuperscript{\rm 3}School of Computer Science and Technology, Beijing Institute of Technology, Beijing, China\\
    \textsuperscript{\rm 4}Institute of Advanced Intelligence and Computing, Agency for Science, Technology and Research (A*STAR), Singapore\\
    \textsuperscript{\rm 5}Singapore Management University, Singapore\\
    \{li\_ao, yongxinge, lhjlcr\}@cqu.edu.cn, shuanghong@bit.edu.cn, zhao\_heng@a-star.edu.sg, tyzhou@smu.edu.sg
}
\begin{document}

\maketitle

\begin{abstract}
    Multimodal large language models are now the prevailing approach to video temporal grounding, verbalizing the timestamps of a queried moment in a textual response. Such a response is equally fluent whether its timestamps are accurate or erroneous, providing no calibrated indication of how reliable the estimate is. In this paper, we formalize reliable temporal grounding as a risk control problem and turn the point estimate into an interval with a bound on the risk of missing the event. Making such intervals adapt to per-query difficulty requires estimating how far each boundary may deviate outward, typically by training an auxiliary regressor. We show that generative grounders already carry this signal. Sampling the same query multiple times produces a distribution over timestamps whose per-boundary spread estimates the required outward expansion. Building on this observation, we propose Conformal Temporal Grounding (ConfTG), a training-free framework with distribution-free, finite-sample risk guarantees. Specifically, ConfTG calibrates the expansion on calibration data via conformal risk control so that the expected recall exceeds a prescribed level. The validity of this guarantee rests entirely on the calibration step, and a poor spread estimate may widen the intervals but cannot compromise the bound. Experiments confirm that the realized risk matches every prescribed level within split-to-split variation and that the resulting intervals remain practically informative at modest overhead.
\end{abstract}

\section{Introduction}

Video Temporal Grounding (VTG) aims to localize the temporal segment in an untrimmed video that semantically corresponds to a given natural language query \cite{CharadesSTA_2017}. The task serves as a key capability for video question answering, video-based dialogue, and other video-language applications \cite{VTG_Survey_2023}. While VTG has been studied under diverse formulations, the widespread adoption of Multimodal Large Language Models (MLLMs) has shifted the dominant paradigm toward conditional autoregressive generation, where timestamps are verbalized as part of a textual response \cite{VTG_MLLM_Survey_2026}. This formulation replaces task-specific detection architectures with a unified generative interface and has driven significant performance gains \cite{TimeChat_2024, TRACE_2025, VideoITG_2026}. At the same time, it offers no indication of how reliable the generated timestamps are, since fluent text carries no signal about the accuracy of the underlying temporal estimates.

\begin{figure}[t]
    \centering
    \includegraphics[width=\linewidth]{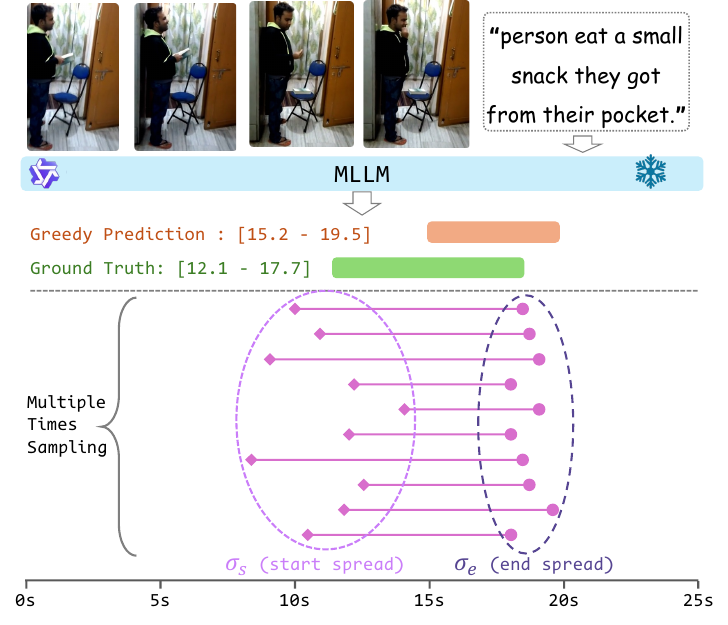}
    \caption{A frozen MLLM produces a greedy prediction that partially misses the queried event. Sampling the same query multiple times under stochastic decoding reveals that the start timestamps scatter widely (large $\sigma_s$) while the end timestamps cluster tightly (small $\sigma_e$). The spread on each boundary tracks its prediction error, giving a per-query, directional difficulty signal without training.}
    \label{fig:intro}
\end{figure}

Quantifying the uncertainty of MLLM outputs offers a natural starting point for assessing the reliability of generated content. Existing methods based on token-level probabilities, agreement among repeated stochastic decodes, and verbalized self-assessments can rank predictions by likely reliability \cite{SelfCheckGPT_2023, SemanticEntropy_2023, Semantic_Energy}. Such rankings are informative but remain heuristic scores, since MLLMs are systematically miscalibrated and high confidence does not translate into a bound on error probability \cite{Xiong_2024}. Beyond heuristic ranking, conformal prediction and its risk-control extensions provide distribution-free, finite-sample bounds that hold regardless of model calibration \cite{CRC_2022,LTT_2021}, and have been applied to language model outputs \cite{Mohri_2024,Quach_2024} and object-detection boxes \cite{Timans_2024}. Adaptive variants such as conformalized quantile regression further tighten the resulting intervals by learning a per-query difficulty estimate \cite{CQR_2019}. Such adaptive methods require training a dedicated regressor on model-specific data, an effort that must be repeated whenever the backbone changes, as in other adaptation of vision-language models \cite{Luo_TIP_2026}. This reliance on auxiliary training limits their applicability to generative temporal grounding, where MLLMs are typically deployed as pre-trained models without modification, and no existing approach provides formal risk guarantees with training-free, per-query~adaptivity.

We therefore formalize temporal grounding as a risk control problem, turning reliability from a heuristic estimate into a provable guarantee. Specifically, we replace the point prediction with an interval and bound the expected omission risk below a prescribed level. Intuitively, omission is the more consequential error, as a segment that falls short of the true event permanently loses evidence, while an overshoot adds content that can later be trimmed \cite{TimeLens}. While a uniform expansion margin suffices to achieve such a bound, it assigns the same margin to every query regardless of difficulty, often producing wider intervals than necessary. An informative interval should instead adapt to per-query difficulty, expanding selectively at each temporal boundary rather than applying a uniform margin everywhere.

Such per-query adaptivity requires a per-boundary difficulty signal, which existing methods obtain by training a dedicated regressor. We observe, however, that generative grounding models already carry this signal. As in the example in \Cref{fig:intro}, sampling the same query multiple times with stochastic decoding produces a distribution over predicted timestamps \cite{Xiong_2024, MLLM_Know}, and the spread of this distribution on each boundary naturally reflects the model's uncertainty about that boundary \cite{UQ_LLM_Survey_2025}. Confident predictions cluster tightly around the greedy estimate, while uncertain ones scatter widely. This spread on each boundary serves as a ready-made directional difficulty estimate, extracted directly from the model's own decoding distribution without any additional training.

Building on this observation, we propose Conformal Temporal Grounding (ConfTG), a training-free framework that wraps any generative grounding model with formal risk guarantees. ConfTG draws on a principled connection to Conformalized Quantile Regression (CQR) \cite{CQR_2019}, treating the generative model as its own quantile regressor. Rather than training a separate estimator, ConfTG samples the same query multiple times under temperature decoding and extracts the empirical quantiles from the resulting timestamps, which are exactly the plug-in estimates that CQR requires. Concretely, ConfTG uses the sampled spread on each boundary as a directional difficulty estimate for each query and calibrates the expansion on a small calibration set via conformal risk control, so that the expected recall of the resulting intervals exceeds a prescribed level. Notably, the validity of this guarantee rests entirely on the calibration step, and a poor spread estimate may widen the intervals but cannot compromise the~bound.

To summarize, our contributions are as follows:
\begin{itemize}
    \item We formulate the reliability of generative temporal grounding as a risk control problem and present ConfTG, to our knowledge the first framework to provide distribution-free, finite-sample guarantees for this task.
    \item We show that stochastic decoding from a generative grounding model can serve as a per-query difficulty estimator, replacing the trained quantile regressors that adaptive conformal methods ordinarily require.
    \item Extensive experiments demonstrate that the realized risk matches every prescribed level within split-to-split variation and that the width required for a given guarantee shrinks as the backbone strengthens, while the guarantee holds regardless of estimation quality.
\end{itemize}

\section{Related Work}

\subsection{Video Temporal Grounding}
Video temporal grounding has evolved from specialist detection architectures~\citep{MomentDETR_2021, Li_MM_2024, Li_TCSVT_2026, HieraMamba_2026} to MLLM-based generative approaches that verbalize timestamps as part of a textual response~\citep{TimeChat_2024,VTimeLLM_2024,LITA_2024,TRACE_2025,TimeSuite_2025,Zhap_STVG_2026,VideoITG_2026,UniversalVTG_2026}, with post-training strategies and decoding strategies further sharpening predictions~\citep{VideoOPD_2026,TaRO_2026,Li_MM_2026}. Progress is assessed exclusively by Recall@tIoU and mean tIoU, improving point accuracy while the single-interval output carries no reliability indication. Because timestamps are embedded in free-form text rather than produced by a structured detection head, the conventional interfaces for uncertainty estimation are unavailable. Our work does not compete with this pursuit but equips an existing grounder with a formal reliability statement; a stronger backbone simply needs less expansion for the same~guarantee.

\subsection{Uncertainty Quantification for LLMs}
A large body of work estimates the trustworthiness of language-model outputs~\citep{UQ_LLM_Survey_2025}, drawing on token probabilities and entropies, verbalized self-assessments~\citep{Kadavath_2022,Xiong_2024}, or agreement among repeated stochastic decodes such as self-consistency checking~\citep{SelfCheckGPT_2023} and semantic entropy~\citep{SemanticEntropy_2023}. These signals can rank predictions by likely reliability, yet they remain heuristic. Modern networks are systematically miscalibrated~\citep{Guo_2017}, and none of these methods bounds the probability that a specific prediction is wrong. The situation is thinner still for multimodal LLMs, where recent work quantifies uncertainty through sampling-based semantic volume~\citep{UMPIRE_2026} but focuses on captioning and question answering rather than structured outputs such as temporal intervals. ConfTG treats all such signals as \emph{shape} information for constructing candidate intervals. The guarantee itself comes from a distribution-free calibration step and therefore survives even when every signal is~unreliable.

\subsection{Conformal Prediction and Risk Control}
Conformal prediction provides finite-sample, distribution-free coverage guarantees for any predictor~\citep{Vovk_2005}, with adaptive variants such as conformalized quantile regression tightening the sets using per-sample difficulty estimates at the cost of training a dedicated model~\citep{CQR_2019}. Conformal risk control extends the guarantee to the expectation of any bounded monotone loss~\citep{CRC_2022}, while Learn-then-Test provides PAC-type guarantees for non-monotone losses via multiple testing~\citep{LTT_2021}. Applications to language models have concentrated on discrete output spaces~\citep{Mohri_2024,Quach_2024,CA_LLM_2026,SCOPE_2026,CSA_2026,CP4Gen_2026}. In vision, the closest analogues are conformal inflation of detector boxes~\citep{Andeol_2023,Timans_2024} and false-negative control for segmentation masks~\citep{CRC_2022}, both calibrating scores from a trained detection head. Temporal grounding shares the recall-oriented geometry of these vision tasks but not their interface, as a generative grounder has no such head. To our knowledge, no prior work applies conformal risk control to this setting. ConfTG does so by drawing difficulty estimates from the model's decoding distribution without a trained regressor, and handles the non-monotone tIoU loss via Learn-then-Test.

\section{Methodology}

\begin{figure*}[t]
    \centering
    \includegraphics[width=0.98\linewidth]{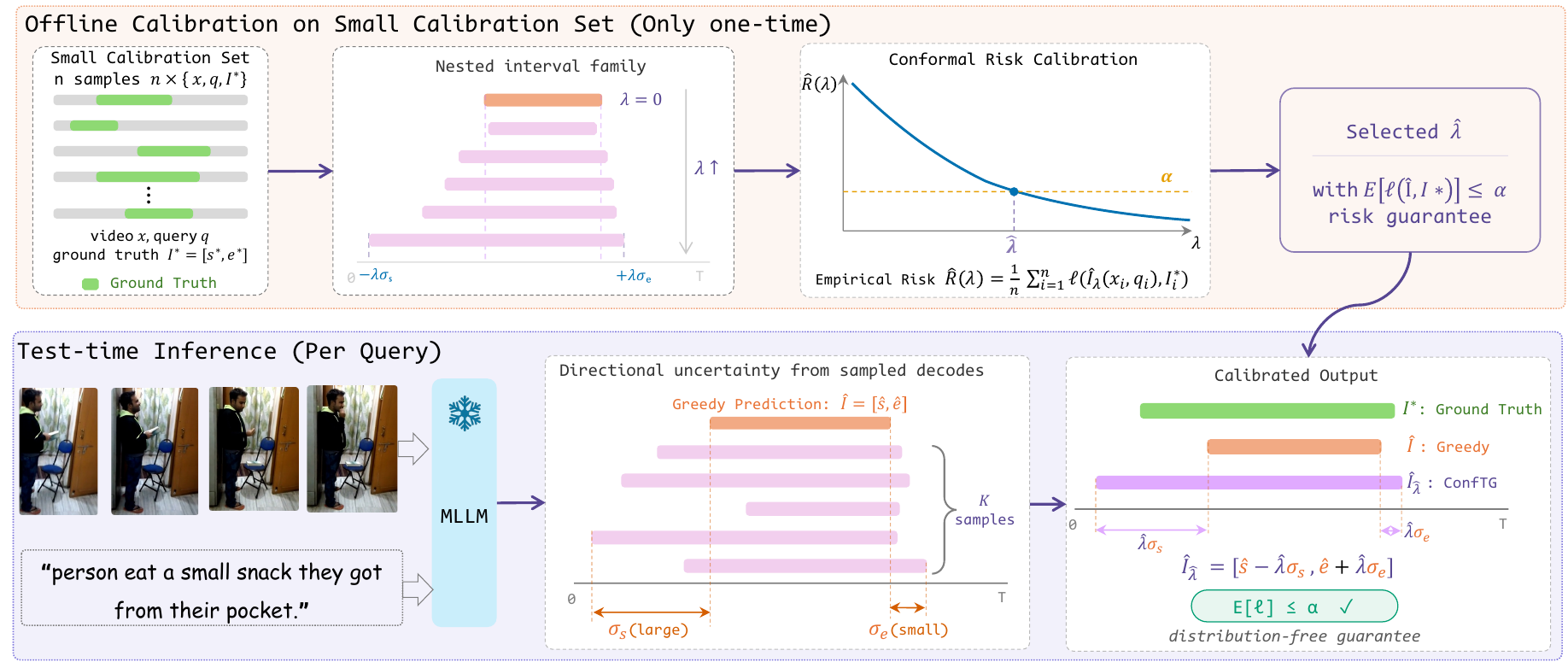}
    \caption{Overview of ConfTG. \textbf{Top:} a calibration set is used to construct the nested interval family $\hat{I}_{\lambda}$ (\Cref{eq:family}) and select $\hat{\lambda}$ via conformal risk control (\Cref{eq:crc}). \textbf{Bottom:} at test time, $K$ sampled decodes yield directional scales $\sigma_s,\sigma_e$ (\Cref{eq:scale}); applying $\hat{\lambda}$ produces $\hat{I}_{\hat{\lambda}}$ with guarantee $\mathbb{E}[\ell]\le\alpha$.}
    \label{fig:framework}
\end{figure*}

\Cref{fig:framework} gives an overview of ConfTG. We first define which risks the output must control (\Cref{sec:formulation}), then show that the model's own decoding distribution supplies the per-query difficulty estimates needed for adaptive intervals (\Cref{sec:construction}), and finally calibrate the expansion to meet a prescribed risk target (\Cref{sec:calibration}).

\subsection{Formulation}
\label{sec:formulation}

Let $x$ be an untrimmed video of duration $T$ and $q$ a language query whose ground-truth moment is an interval $I^{*}=[s^{*},e^{*}]\subseteq[0,T]$. A generative grounding model decodes a textual answer from $(x,q)$ and thereby induces a point estimator $\hat{I}=[\hat{s},\hat{e}]$ of $I^{*}$. The estimation error of $\hat{I}$ follows an unknown distribution that varies across videos, queries, and models, and cannot be inferred from the output alone. Reliability must therefore come from replacing the point estimate with a \emph{set-valued} output $\hat{I}_{\lambda}\supseteq\hat{I}$ whose risk is controlled regardless of that unknown distribution.

What counts as failure follows from how the output is consumed. In practice, grounding output serves as an evidence container whose downstream consumers process only what falls inside $\hat{I}_{\lambda}$ and never see what lies outside. The only irrecoverable failure is therefore \emph{omission}, the part of $I^{*}$ that falls outside the output, whereas including extra content merely dilutes the evidence. We measure failure by the omitted fraction of the event,
\begin{equation}
    \ell_{\mathrm{rec}}\big(\hat{I}_{\lambda}, I^{*}\big) \;=\; 1 - \frac{|\hat{I}_{\lambda}\cap I^{*}|}{|I^{*}|},
    \label{eq:recloss}
\end{equation}
together with its strict binary version $\ell_{\mathrm{miss}} = \mathbf{1}\{I^{*} \not\subseteq \hat{I}_{\lambda}\}$, which declares failure as soon as \emph{any} part of the event is omitted. When a query admits several true occurrences, the losses score the best-covered one, so the guarantee reads as locating one occurrence of the event. The two losses answer different questions. \Cref{eq:recloss} bounds how much evidence is lost on average, while $\ell_{\mathrm{miss}}$ bounds how often any evidence is lost at all. When the application additionally cares about dilution, omission and inclusion must be weighed jointly; the standard loss for this purpose is $\ell_{\mathrm{tIoU}} = 1 - |\hat{I}_{\lambda}\cap I^{*}|/|\hat{I}_{\lambda}\cup I^{*}|$, which is the field's evaluation metric. Unlike the first two losses, $\ell_{\mathrm{tIoU}}$ is not monotone in $\lambda$: enlarging the output can never increase $\ell_{\mathrm{rec}}$ or $\ell_{\mathrm{miss}}$, but it can increase $\ell_{\mathrm{tIoU}}$ because the union grows alongside the intersection. This distinction determines the calibration procedure for each loss.

The goal is then to produce, for a prescribed risk level $\alpha$ and a chosen loss $\ell$, an output satisfying
\begin{equation}
    \mathbb{E}\big[\ell(\hat{I}_{\lambda}, I^{*})\big] \le \alpha .
    \label{eq:goal}
\end{equation}
We work in the split-conformal setting, assuming only that a calibration set of $n$ labeled queries is available and exchangeable with the test query. Nothing is assumed about the data distribution, the accuracy of the grounder, or the quality of any confidence signal derived from it, and the construction below makes \Cref{eq:goal} hold without any of~these.

\subsection{The Model as Its Own Quantile Regressor}
\label{sec:construction}

Achieving the bound in \Cref{eq:goal} requires a family of candidate intervals, and how well that family adapts to per-query difficulty determines how narrow the calibrated output can be. Adaptive conformal methods typically shape this family through a trained difficulty estimator, and conformalized quantile regression, for instance, fits a dedicated quantile model whose predictions the calibration step then corrects~\citep{CQR_2019}. For a frozen generative grounder, however, this route is unavailable, since there is no trainable head to repurpose. Training turns out to be unnecessary. An autoregressive decoder already defines a predictive distribution over complete answers, and temperature sampling draws from it. The empirical quantiles of a few sampled decodes are therefore exactly the plug-in quantile estimates that quantile-based calibration requires, supplied by the model itself. ConfTG exploits this correspondence by performing conformalized quantile regression in which the quantile regressor is the generative model under its own decoding randomness, regardless of its training.

The losses in \Cref{sec:formulation} dictate which quantiles to extract. Because omission risk is a \emph{per-boundary, directional} quantity, the start boundary may be reliable while the end boundary is not, and expansion is needed only on the side that errs. We therefore draw $K$ temperature samples, parse their timestamps $\{s_k\}$ and $\{e_k\}$, and take per boundary the distance from the greedy value to the outer quantile,
\begin{equation}
    \begin{aligned}
        \sigma_{s} & = \max\big(\hat{s} - Q_{\delta}(\{s_k\}),\ \varepsilon T\big),   \\
        \sigma_{e} & = \max\big(Q_{1-\delta}(\{e_k\}) - \hat{e},\ \varepsilon T\big),
    \end{aligned}
    \label{eq:scale}
\end{equation}
with $\delta=0.1$ and a small floor $\varepsilon T$, where $Q_{\delta}$ denotes the empirical $\delta$-quantile with linear interpolation. We prefer the outer quantile over a symmetric spread statistic because omission risk depends on how far each boundary may need to move outward, not on how much the samples scatter in general. If the sampled starts scatter far below $\hat{s}$, the event plausibly begins earlier, and that is the direction in which expansion is needed; scatter on the harmless side carries no such implication and is deliberately ignored. Alternative estimates, including symmetric standard deviations and single-pass token-distribution statistics, fit the same interface and are compared as ablations in \Cref{sec:exp-ablation}. When an answer cannot be parsed into timestamps, the prediction falls back to the full video with $\sigma_{s}=\sigma_{e}=T$, on the calibration and test sides alike, so exchangeability is~preserved.

The scales define a one-parameter output family,
\begin{equation}
    \hat{I}_{\lambda} = \big[\hat{s} - \lambda\,\sigma_{s},\ \hat{e} + \lambda\,\sigma_{e}\big] \cap [0, T],
    \qquad \lambda \ge 0 ,
    \label{eq:family}
\end{equation}
which is nested in $\lambda$, equals the raw prediction at $\lambda=0$, and reaches the whole video at the finite value $\lambda_{\max}=1/\varepsilon$ thanks to the floor, so the monotone losses vanish there. Within this family, $\lambda$ controls a single global trade-off between width and safety, while the per-query, per-side scales route the additional width to the boundary that needs it. A confident prediction whose samples cluster tightly receives almost no expansion; an uncertain one whose samples scatter widely receives correspondingly more, mostly on the uncertain side.

\subsection{Calibrating the Guarantee}
\label{sec:calibration}
With the nested family $\hat{I}_\lambda$ in hand, it remains to choose $\lambda$ so that \Cref{eq:goal} is satisfied. Let $\widehat{R}(\lambda)$ denote the empirical risk of $\hat{I}_{\lambda}$ on the calibration set,
\begin{equation}
    \widehat{R}(\lambda) \;=\; \frac{1}{n}\sum_{i=1}^{n}\ell\big(\hat{I}_{\lambda}(x_i,q_i),\,I^{*}_i\big).
    \label{eq:emprisk}
\end{equation}
Conformal Risk Control (CRC)~\citep{CRC_2022} then selects the smallest admissible expansion,
\begin{equation}
    \hat{\lambda} = \inf\Big\{\lambda :\ \tfrac{n}{n+1}\widehat{R}(\lambda) + \tfrac{B}{n+1} \le \alpha \Big\},
    \label{eq:crc}
\end{equation}
where $B$ bounds the loss ($B=1$ throughout); the threshold is well defined whenever $\alpha \ge B/(n+1)$.

\begin{theorem}[validity; \citealp{CRC_2022}]
    \label{thm:crc}
    Let the family be nested as in \Cref{eq:family}, and for each sample let $\lambda \mapsto \ell(\hat{I}_{\lambda}, I^{*})$ be non-increasing, right-continuous, bounded by $B$, and satisfy $\ell(\hat{I}_{\lambda_{\max}}, I^{*}) \le \alpha$. If calibration and test samples are exchangeable, then $\hat{I}_{\hat{\lambda}}$ with $\hat{\lambda}$ from \Cref{eq:crc} satisfies $\mathbb{E}\big[\ell(\hat{I}_{\hat{\lambda}}, I^{*})\big] \le \alpha$.
\end{theorem}

The construction satisfies these premises. Both $\ell_{\mathrm{rec}}$ and $\ell_{\mathrm{miss}}$ are non-increasing and right-continuous along the nested family, and the floor in \Cref{eq:scale} makes $\hat{I}_{\lambda_{\max}}$ the full video, where both losses vanish. For the binary loss the search in \Cref{eq:crc} even collapses to a closed form. The per-sample score $E_i = \max\big((\hat{s}_i - s^{*}_i)/\sigma_{s,i},\ (e^{*}_i - \hat{e}_i)/\sigma_{e,i},\ 0\big)$ is the smallest expansion that fully covers the event of calibration sample $i$, and $\hat{\lambda}$ is the $\lceil (n{+}1)(1{-}\alpha)\rceil$-th smallest score, recovering split conformal prediction~\citep{Vovk_2005}. Crucially, the conditions of \Cref{thm:crc} never reference the quality of the scales in \Cref{eq:scale}. A poor scale misallocates expansion and widens the calibrated intervals, but it cannot break the bound. Validity rests on the calibration step alone; the scale affects only how efficiently the resulting budget is~spent.

\paragraph{Controlling the non-monotone loss.}
For $\ell_{\mathrm{tIoU}}$ the premise of \Cref{thm:crc} fails, because expanding the interval grows the union alongside the intersection, making the loss non-monotone in $\lambda$. A threshold rule like \Cref{eq:crc} is therefore no longer sound. We instead calibrate with Learn-then-Test~\citep{LTT_2021}, which assigns each candidate $\lambda$ on a coarse grid the null hypothesis that its true risk exceeds $\alpha$, tests the resulting Hoeffding $p$-values with Bonferroni correction at level $\delta_{\mathrm{c}}$, and returns the certified candidate with the smallest empirical risk. The guarantee is of PAC type, $\mathbb{P}(\mathbb{E}[\ell_{\mathrm{tIoU}}] \le \alpha) \ge 1-\delta_{\mathrm{c}}$, over an i.i.d.\ draw of the calibration set. Because it requires i.i.d.\ samples rather than the weaker exchangeability of \Cref{thm:crc}, the two guarantees are not directly comparable, and we always report them separately. When no candidate certifies, the procedure abstains, indicating that the requested risk level is not attainable with the given~backbone.

Even without direct tIoU calibration, omission control constrains tIoU whenever the output stays tight.

\begin{proposition}[from omission control to tIoU]
    \label{prop:bridge}
    For any sample on which $\hat{I}_{\lambda}$ attains recall at least $1-a$ and width ratio $|\hat{I}_{\lambda}|/|I^{*}| \le \rho$, it holds that $\mathrm{tIoU}(\hat{I}_{\lambda}, I^{*}) \ge \frac{1-a}{\rho + a}$.
\end{proposition}

\begin{proof}
    By inclusion--exclusion, $|\hat{I}_{\lambda}\cup I^{*}| = |\hat{I}_{\lambda}| + |I^{*}| - |\hat{I}_{\lambda}\cap I^{*}| \le (\rho + a)\,|I^{*}|$, while $|\hat{I}_{\lambda}\cap I^{*}| \ge (1-a)\,|I^{*}|$.
\end{proof}

\Cref{prop:bridge} turns a recall guarantee together with the \emph{observed} width statistics into interpretable tIoU statements without invoking LTT. Direct LTT calibration remains preferable when the tIoU level must be certified in advance.

\paragraph{From marginal to group-conditional validity.}
The bound in \Cref{thm:crc} is marginal, holding on average over queries, and distribution-free \emph{conditional} validity is impossible in a nontrivial sense~\citep{Barber_2021}. Subgroups of different difficulty can therefore sit on different sides of the target level. Where per-group validity matters, we partition the calibration set by any attribute fixed in advance, such as the magnitude of the extracted scale, calibrate \Cref{eq:crc} within each bin, and apply the bin-specific $\hat{\lambda}$ at test time. This Mondrian variant establishes the guarantee within every bin, at the cost of one calibration per bin.

\section{Experiments}

We evaluate ConfTG on four benchmarks with four primary configurations (\Cref{sec:exp-main}), test generalization across two model families from 0.8B to 27B (\Cref{sec:exp-backbone}), and examine the key design choices (\Cref{sec:exp-ablation}).

\subsection{Experimental Settings}

\paragraph{Datasets.}
We evaluate on four standard VTG benchmarks. \emph{Charades-STA}~\citep{CharadesSTA_2017} contains short indoor activity videos with 3{,}720 test query-moment pairs and serves as the primary benchmark. \emph{ActivityNet Captions}~\citep{ANetCaptions_2017} provides 17{,}031 evaluation queries over long, open-domain videos. \emph{TACoS}~\citep{TACoS_2013} covers 4{,}001 queries over a small set of very long cooking videos with fine-grained actions, the hardest regime for current MLLM grounders. \emph{QVHighlights}~\citep{MomentDETR_2021} adds 1{,}550 validation queries with multi-window ground truth and the strongest backbone performance, completing the capability spectrum. Since conformal calibration requires labeled data that is exchangeable with the test queries, we split each benchmark's evaluation set into a calibration half and a test half at the \emph{video} level, never at the query level, because queries of the same video share visual content and letting them straddle the split would break exchangeability.

\paragraph{Evaluation metrics.}
A risk guarantee is trivial when the output may span the whole video, so validity and efficiency must be assessed together. \emph{Validity} is measured by the empirical test risk of the calibrated output, which should not exceed the target $\alpha$. We report it as mean $\pm$ std over 30 random video-level splits, since a guarantee holding on average over calibration draws can fluctuate on a single split. \emph{Efficiency} is the average fraction of the video that the output occupies, $\mathrm{MNW} = \frac{1}{m}\sum_j |\hat{I}_{\hat{\lambda}}(x_j,q_j)| / T_j$. MNW is the share of the video still to be processed, the analog of prediction-set size in conformal classification. $\mathrm{MNW}=1$ marks the trivial always-cover solution. We also report mIoU and R@\{0.3, 0.5\} of the calibrated intervals and of the raw point predictions. As ConfTG is a wrapper, the point prediction is retained and these metrics quantify the added output.

\begin{table}[t]
    \centering\small
    \begin{tabular}{@{}l@{\hspace{8pt}}l@{\hspace{8pt}}c@{\hspace{8pt}}c@{\hspace{8pt}}c@{\hspace{8pt}}c@{\hspace{8pt}}c@{}}
        \toprule
        Config. & Output        & MNW$\downarrow$ & $\mathbb{E}[\mathrm{rec}]$ & mIoU          & R@.3          & R@.5          \\
        \midrule
        \multirow{4}{*}{\shortstack[l]{Charades\\Qwen3.5}}
                & point         & .296            & .744                       & 61.4          & 83.3          & 70.5          \\
                & $\pm 2\sigma$ & .491            & .907                       & 54.2          & 81.7          & 59.8          \\
                & fixed         & .511            & .901                       & 48.3          & 83.5          & 49.3          \\
                & ConfTG        & \textbf{.459}   & .902                       & \textbf{56.9} & 83.5          & 62.4          \\
        \midrule
        \multirow{4}{*}{\shortstack[l]{ANet\\Qwen3.5}}
                & point         & .326            & .567                       & 42.0          & 56.3          & 40.0          \\
                & $\pm 2\sigma$ & .640            & .861                       & 44.2          & 64.7          & 40.3          \\
                & fixed         & .700            & .902                       & 39.8          & 59.5          & 32.3          \\
                & ConfTG        & \textbf{.682}   & .899                       & \textbf{42.4} & \textbf{62.7} & 36.3          \\
        \midrule
        \multirow{4}{*}{\shortstack[l]{TACoS\\Qwen3.5}}
                & point         & .053            & .399                       & 34.4          & 44.9          & 35.5          \\
                & $\pm 2\sigma$ & .464            & .852                       & 20.7          & 27.7          & 11.2          \\
                & fixed         & .631            & .904                       & 11.5          & 8.5           & 2.8           \\
                & ConfTG        & \textbf{.486}   & .888                       & \textbf{21.5} & \textbf{28.5} & \textbf{13.2} \\
        \midrule
        \multirow{4}{*}{\shortstack[l]{QVHL\\Qwen3.5}}
                & point         & .276            & .832                       & 67.1          & 83.5          & 71.7          \\
                & $\pm 2\sigma$ & .935            & .989                       & 26.7          & 26.1          & 13.5          \\
                & fixed         & .325            & .906                       & 60.9          & 85.4          & 69.9          \\
                & ConfTG        & \textbf{.321}   & .904                       & \textbf{62.4} & \textbf{85.5} & \textbf{70.1} \\
        \bottomrule
    \end{tabular}
    \caption{Operating characteristics at $\alpha=0.1$ (expected-recall control), mean over 10 video-level splits. \emph{point}: raw prediction, no guarantee. \emph{$\pm 2\sigma$}: widened by two sampled standard deviations, uncalibrated. \emph{fixed}: non-adaptive calibrated guarantee. \emph{ConfTG}: adaptive calibrated guarantee with the best per-sample scale. Bold: best guaranteed output.}
    \label{tab:main}
\end{table}

\paragraph{Implementation details.}
We instantiate ConfTG on a frozen Qwen3.5-4B backbone~\citep{Qwen35Omni_2026}, without any fine-tuning. The point prediction is decoded greedily and the uncertainty estimate uses $K{=}5$ sampled decodes, for a measured end-to-end cost of $2.5\times$ a single greedy pass since the video prefix is encoded once. The scales use outer decile $\delta=0.1$ and floor $\varepsilon=0.02$. Unless stated otherwise, the headline guarantee is expected-recall control at $\alpha=0.1$ and all results are averaged over 30 random~splits.

\begin{figure}[t]
    \centering
    \includegraphics{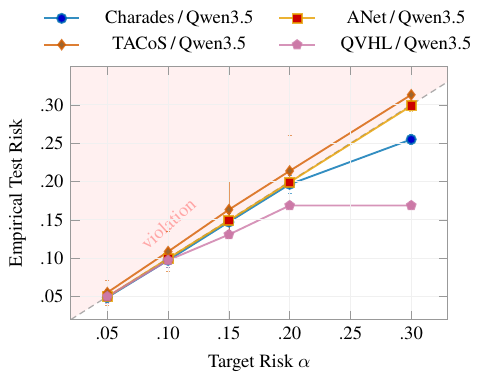}
    \caption{Empirical test risk versus target $\alpha$ (expected-recall control, mean $\pm$ std over 30 video-level splits). All configurations track the diagonal within one standard deviation; TACoS shows higher variance due to its small video pool.}
    \label{fig:validity}
\end{figure}

\subsection{Main Results}
\label{sec:exp-main}

Over 30 random splits, the empirical test risk of expected-recall control never exceeds $\alpha$ by more than one standard deviation on any configuration or at any target level (\Cref{fig:validity}; std $\le 0.012$ except on TACoS, whose small video pool raises split variance). Strict miss control behaves~identically.

\begin{table}[t]
    \centering\small
    \begin{tabular}{@{}l@{\hspace{8pt}}c@{\hspace{8pt}}c@{\hspace{8pt}}c@{\hspace{8pt}}c@{\hspace{8pt}}c@{\hspace{8pt}}c@{}}
        \toprule
        \multirow{2}{*}{Model} & \multicolumn{3}{c}{Charades-STA} & \multicolumn{3}{c}{QVHighlights}                                         \\
        \cmidrule(lr){2-4}\cmidrule(lr){5-7}
                               & mIoU                             & MNW                              & $\Delta$\% & mIoU & MNW  & $\Delta$\% \\
        \midrule
        Qwen3.5-0.8B           & 41.3                             & .741                             & $+5.3$     & 34.2 & .688 & $-0.1$     \\
        Qwen3.5-2B             & 48.5                             & .711                             & $+2.8$     & 55.4 & .634 & $-0.2$     \\
        Qwen3.5-9B             & 57.6                             & .637                             & $+5.0$     & 67.7 & .478 & $+1.0$     \\
        Qwen3.5-27B            & 64.7                             & .454                             & $+6.7$     & 59.6 & .380 & $+4.1$     \\
        \midrule
        InternVL-1B            & 13.1                             & .878                             & $-5.7$     & 8.8  & .869 & $-3.9$     \\
        InternVL-2B            & 16.7                             & .869                             & $-15.7$    & 14.0 & .862 & $-6.8$     \\
        InternVL-4B            & 34.8                             & .814                             & $-11.2$    & 7.5  & .866 & $-4.2$     \\
        InternVL-8B            & 20.2                             & .829                             & $-4.7$     & 5.6  & .861 & $-1.8$     \\
        \bottomrule
    \end{tabular}
    \caption{Backbone sweep at $\alpha=0.1$ (expected recall). All 16 configurations match the target (realized risk $0.097$--$0.101$). MNW is the width under adaptive calibration; $\Delta\%$ is its reduction versus fixed calibration (positive = narrower).}
    \label{tab:backbone}
\end{table}

With validity established, we turn to efficiency (\Cref{tab:main}). The raw point prediction achieves only $74.4\%$ expected recall on Charades-STA, leaving a substantial gap that the certified intervals close. Those intervals occupy a third to two thirds of the video, far from the trivial always-cover solution, and adaptive calibration narrows them further by concentrating expansion on the uncertain~boundary. The wider intervals reduce mIoU and R@0.5 relative to the point prediction, but the degradation stays moderate on the stronger backbones: on QVHL/Qwen3.5, ConfTG retains $93\%$ of the point mIoU ($62.4$ vs.\ $67.1$) while guaranteeing $90\%$ expected~recall. On TACoS, where the backbone is weakest, the guarantee demands nearly half the video and dilution dominates.

The same pattern holds for the non-monotone tIoU loss, where the certified level from Learn-then-Test tightens with backbone strength. On TACoS, no level below $0.7$ certifies on any split, so the procedure abstains.

\subsection{Cross-Backbone Generalization}
\label{sec:exp-backbone}

Since the guarantee rests on exchangeability alone, ConfTG should transfer to unseen backbones unchanged. We verify this on Qwen3.5 at four sizes (0.8B, 2B, 9B, 27B) and InternVL3.5 at four sizes (1B, 2B, 4B, 8B), adding 16 configurations across Charades-STA and QVHighlights (\Cref{tab:backbone}).

\begin{figure}[t]
    \centering
    \includegraphics{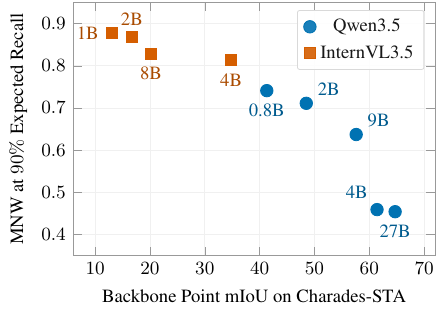}
    \caption{MNW versus backbone point mIoU on Charades-STA ($\alpha=0.1$, expected recall). Qwen3.5 models show a clear downward trend as capability grows. InternVL3.5 models cluster at high MNW regardless of size, as their sampling distributions carry little per-query information and the framework falls back to non-adaptive calibration. All configurations satisfy the guarantee (realized risk $0.097$--$0.101$).}
    \label{fig:capability}
\end{figure}

Every configuration has realized risk within one standard deviation of $\alpha = 0.1$, including models whose point accuracy is near random (InternVL-8B on QVHighlights, mIoU $5.6$). The interval width tracks model capability (\Cref{fig:capability}). Qwen3.5 intervals are informative (MNW $0.38$--$0.74$), while InternVL3.5 models cluster at $0.81$--$0.88$. A stronger backbone buys the same guarantee at lower cost.

\begin{table}[t]
    \centering\small
    \begin{tabular}{@{}l@{\hspace{5pt}}c@{\hspace{5pt}}c@{\hspace{5pt}}c@{\hspace{5pt}}c@{}}
        \toprule
        \multirow{2}{*}{Scale Source} & QVHL          & ANet          & Charades      & TACoS         \\
                                      & Qwen3.5       & Qwen3.5       & Qwen3.5       & Qwen3.5       \\
        \midrule
        non-adaptive (fixed)          & .325          & .700          & .511          & .631          \\
        single-pass logit entropy     & .321          & \textbf{.685} & .500          & .622          \\
        trained QR (single-pass)      & \textbf{.305} & .708          & .499          & .518          \\
        sampling std                  & .329          & .689          & .482          & .506          \\
        self-quantile (ours)          & .325          & .689          & \textbf{.459} & \textbf{.486} \\
        \midrule
        reduction vs.\ fixed          & $-0.1\%$      & $-1.6\%$      & $-10.1\%$     & $-22.9\%$     \\
        \bottomrule
    \end{tabular}
    \caption{Mean normalized width at $\alpha=0.1$ (expected recall) by the source of the per-sample scale, all under the identical guarantee (mean over 10 video-level splits). Bold marks the narrowest; the self-quantile is best or statistically tied among training-free scales on every configuration.}
    \label{tab:quantile}
\end{table}

Within the Qwen3.5 family, the benefit of adaptivity follows the same~pattern. All Qwen3.5 sizes on Charades-STA gain from adaptivity ($+2.8\%$ to $+6.7\%$), with the strongest model (27B) gaining the most. All InternVL3.5 configurations show zero or negative savings, because their sampling distributions carry little per-query information about boundary difficulty. In this regime the framework falls back to non-adaptive calibration without compromising the~bound.

\subsection{Ablation Study}
\label{sec:exp-ablation}

\begin{table}[t]
    \centering\small
    \begin{tabular}{lccc@{\hskip 8pt}cccc}
        \toprule
        \multirow{2}{*}{Config.} & \multicolumn{3}{c}{Sampling Budget $K$} & \multicolumn{4}{c}{Calibration Videos}                                    \\
        \cmidrule(lr){2-4}\cmidrule(lr){5-8}
                                 & 3                                       & 5                                      & 10   & 50   & 100  & 200  & all  \\
        \midrule
        Charades                 & .481                                    & .458                                   & .452 & .440 & .469 & .454 & .452 \\
        ANet                     & .697                                    & .682                                   & .670 & .680 & .685 & .690 & .685 \\
        \bottomrule
    \end{tabular}
    \caption{MNW at $\alpha{=}0.1$ as the sampling budget and the calibration-set size vary. The realized risk stays on target ($0.09$--$0.12$) at every operating point.}
    \label{tab:ablation}
\end{table}

\paragraph{Scale source.}
All results above use the directional self-quantile as the per-sample scale, but the guarantee holds for any scale. \Cref{tab:quantile} compares five options under the identical guarantee, so width differences reflect only how well each scale ranks per-query difficulty. The directional self-quantile is the best or statistically tied training-free option on every configuration ($.459\pm.010$ against $.482\pm.008$ for the runner-up on Charades-STA; $.325\pm.008$ against $.321\pm.007$ on QVHighlights), saving up to $10.1\%$ on Charades-STA and $22.9\%$ on TACoS relative to non-adaptive calibration. It is also narrower than a trained quantile regressor, which consumes half the calibration budget for training, on three of four configurations, the exception being QVHighlights. Even when the trained regressor is given access to the sampling statistics as additional features, it does not overtake the self-quantile on three of four configurations, indicating that once the sampled decodes are available, training adds no further information. The adaptive saving tracks two factors, how dispersed the per-query expansion requirement is and how well the scale ranks it. On TACoS both are high, giving the largest saving; on QVHighlights the sampled spread saturates near the video duration and the scales nearly coincide.

\paragraph{Robustness to scale quality.}
The theory predicts that a poor scale widens the intervals but cannot break the bound. To test this directly, we construct two controlled baselines that preserve the marginal distribution of the self-quantile scale but destroy its alignment with true per-query difficulty. A \emph{permuted} baseline randomly reassigns scale values across queries, while an \emph{anti-aligned} baseline assigns the largest scales to the queries with the smallest true deficits, an oracle worst case. Across all configurations, the realized risk remains between $0.094$ and $0.112$ under both manipulations, confirming that validity is invariant to scale informativeness. The price appears entirely in width. The permuted scale widens the intervals by $5$--$8\%$ over non-adaptive calibration, and the anti-aligned scale by $17$--$33\%$. These controls also confirm that the adaptive saving of the self-quantile is attributable to its alignment with the true deficit rather than to any other property of the scale~distribution.

\begin{figure}[t]
    \centering
    \includegraphics{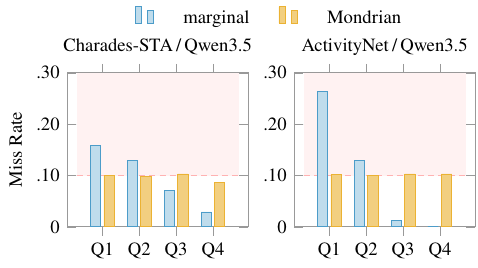}
    \caption{Per-group miss rate across scale-magnitude quartiles (Q1\,=\,most confident, Q4\,=\,most uncertain; target $\alpha{=}0.1$). The shaded region marks where miss rate exceeds the target. Marginal calibration over-covers uncertain queries at the expense of confident ones; Mondrian calibration restores the target in every quartile.}
    \label{fig:mondrian}
\end{figure}

\paragraph{Sampling budget and calibration size.}
Two practical parameters govern the cost--efficiency trade-off, the sampling budget $K$ and the calibration-set size (\Cref{tab:ablation}). Reducing the decodes from $K{=}10$ to $K{=}5$ changes MNW by at most $0.015$, and $K{=}3$ remains competitive ($< 0.03$ wider). About $50$ calibration videos ($\approx 100$ queries on Charades-STA) come within $0.03$ MNW of the full-data width, and the realized risk stays on target at every size. Changing the risk level, the loss, or the grouping re-runs only calibration.

\paragraph{Per-group calibration.}
Because the guarantee in \Cref{thm:crc} is marginal, realized risk can vary across subgroups of differing difficulty. On Charades-STA, marginal calibration spans miss rates from $0.029$ to $0.158$ across scale-magnitude quartiles (\Cref{fig:mondrian}). Mondrian calibration with four bins restores the target in every quartile ($0.086$--$0.103$) at a width cost of at most $+0.03$~MNW.

\section{Conclusion}

ConfTG equips generative temporal grounding with training-free, distribution-free, finite-sample risk guarantees by treating the grounder's own decoding distribution as a plug-in quantile regressor and calibrating the resulting intervals through conformal risk control. Validity rests entirely on the calibration step, so the guarantee holds even when the uncertainty estimate is uninformative, while better estimates translate directly into narrower intervals. Extensive experiments confirm that the realized risk matches every prescribed level within split-to-split variation, with the width required for a given guarantee shrinking as the backbone~strengthens.

\section*{Acknowledgments}
This work is supported by the National Natural Science Foundation of China (621762673083, 621760316031), the Fundamental Research Funds for the Central Universities (2023CDJYGRHZD05), the Japan Science and Technology Agency (JST) and the Agency for Science, Technology and Research (A*STAR) under the Japan-Singapore Joint Call (No. R24I6IR133), and the China Scholarship Council.

\bibliography{reference}

\appendix
\twocolumn[{\centering\LARGE\bfseries Supplementary Material\par\vskip 1.5em}]

\renewcommand{\topfraction}{0.95}
\renewcommand{\bottomfraction}{0.9}
\renewcommand{\textfraction}{0.05}
\renewcommand{\dbltopfraction}{0.95}
\setcounter{topnumber}{4}
\setcounter{bottomnumber}{3}
\setcounter{totalnumber}{6}

This supplementary material contains the complete theoretical analysis of ConfTG (\Cref{sec:theory}), implementation details deferred from the main text (\Cref{sec:impl}), and additional experimental results (\Cref{sec:addexp}). Numbering of theorems and equations continues from the main text; \Cref{thm:crc-supp} and \Cref{prop:bridge-supp} below correspond to \Cref{thm:crc} and \Cref{prop:bridge} of the main text.

\section{Theoretical Analysis}
\label{sec:theory}

\subsection{Setup and Notation}

For a query with video duration $T$, the grounding model produces a point prediction $\hat{I} = [\hat{s}, \hat{e}] \subseteq [0, T]$ and per-side scales $\sigma_s, \sigma_e \ge \varepsilon T$ with $\varepsilon > 0$ (main text \Cref{eq:scale}). The candidate family is
\begin{equation}
    \begin{gathered}
        \hat{I}_{\lambda} \;=\; \big[\hat{s} - \lambda \sigma_s,\; \hat{e} + \lambda \sigma_e\big] \cap [0, T],\\
        \lambda \in [0, \lambda_{\max}],\qquad \lambda_{\max} = 1/\varepsilon .
    \end{gathered}
    \label{eq:sfamily}
\end{equation}
The ground-truth moment is $I^{*} = [s^{*}, e^{*}] \subseteq [0, T]$ with $|I^{*}|>0$ (for multi-window queries, every loss below is evaluated against the best-covered window; all statements apply verbatim). The losses are
\begin{align}
    \ell_{\mathrm{rec}}(\hat{I}_{\lambda}, I^{*})  & = 1 - \frac{|\hat{I}_{\lambda} \cap I^{*}|}{|I^{*}|}, \notag                 \\
    \ell_{\mathrm{miss}}(\hat{I}_{\lambda}, I^{*}) & = \mathbf{1}\{ I^{*} \not\subseteq \hat{I}_{\lambda} \}, \notag              \\
    \ell_{\mathrm{tIoU}}(\hat{I}_{\lambda}, I^{*}) & = 1 - \frac{|\hat{I}_{\lambda} \cap I^{*}|}{|\hat{I}_{\lambda} \cup I^{*}|}.
    \label{eq:slosses}
\end{align}
We write $Z_i = (x_i, q_i, I^{*}_i)$, $i = 1, \dots, n$ for the calibration samples, $Z_{n+1}$ for the test sample, $L_i(\lambda) = \ell(\hat{I}_{\lambda}(x_i, q_i), I^{*}_i)$ for the loss trajectory of sample $i$, and
\begin{equation}
    \widehat{R}_n(\lambda) = \frac{1}{n} \sum_{i=1}^{n} L_i(\lambda), \qquad
    \widehat{R}_{n+1}(\lambda) = \frac{1}{n+1} \sum_{i=1}^{n+1} L_i(\lambda)
\end{equation}
for the empirical risks with and without the test point.

\begin{assumption}[exchangeability; \citealp{Vovk_2005}]
    \label{ass:exch}
    $Z_1, \dots, Z_{n+1}$ are exchangeable: their joint distribution is invariant under permutations.
\end{assumption}

Nothing else is assumed. In particular, no assumption is placed on the data distribution, on the accuracy of the grounder, or on any relationship between the scales $\sigma_s, \sigma_e$ and the true errors; \cref{lem:structure} below holds pointwise for every realization, and \cref{thm:crc-supp} holds under \cref{ass:exch} alone.

\subsection{Structural Properties of the Family and Losses}

\begin{lemma}[structure]
    \label{lem:structure}
    For every sample and every realization of $(\hat{I}, \sigma_s, \sigma_e, I^{*})$:
    \begin{enumerate}
        \item[(i)] (nestedness) $\lambda \le \lambda' \implies \hat{I}_{\lambda} \subseteq \hat{I}_{\lambda'}$;
        \item[(ii)] (monotone losses) $\lambda \mapsto \ell_{\mathrm{rec}}(\hat{I}_{\lambda}, I^{*})$ and $\lambda \mapsto \ell_{\mathrm{miss}}(\hat{I}_{\lambda}, I^{*})$ are non-increasing and right-continuous on $[0, \lambda_{\max}]$;
        \item[(iii)] (terminal coverage) $\hat{I}_{\lambda_{\max}} = [0, T]$, hence $\ell_{\mathrm{rec}} = \ell_{\mathrm{miss}} = 0$ at $\lambda_{\max}$.
    \end{enumerate}
\end{lemma}

\begin{proof}
    (i) The lower endpoint $\max(0, \hat{s} - \lambda \sigma_s)$ is non-increasing and the upper endpoint $\min(T, \hat{e} + \lambda \sigma_e)$ non-decreasing in $\lambda$, since $\sigma_s, \sigma_e \ge \varepsilon T > 0$.

    (ii) By (i), $|\hat{I}_{\lambda} \cap I^{*}|$ is non-decreasing in $\lambda$, so $\ell_{\mathrm{rec}}$ is non-increasing; $\ell_{\mathrm{miss}} = \mathbf{1}\{\ell_{\mathrm{rec}} > 0\}$ inherits monotonicity. For right-continuity, both endpoints of $\hat{I}_{\lambda}$ are continuous (piecewise-linear) functions of $\lambda$, so $g(\lambda) := |\hat{I}_{\lambda} \cap I^{*}|$ is continuous and $\ell_{\mathrm{rec}}$ is continuous, hence right-continuous. For $\ell_{\mathrm{miss}}$, let $\lambda^{*} = \inf\{\lambda : g(\lambda) = |I^{*}|\}$ (finite by (iii)). By continuity of $g$ the infimum is attained, so $\ell_{\mathrm{miss}}(\lambda) = \mathbf{1}\{\lambda < \lambda^{*}\}$, which is right-continuous: its value and its right limit at $\lambda^{*}$ both equal $0$.

    (iii) At $\lambda_{\max} = 1/\varepsilon$: $\hat{s} - \lambda_{\max}\sigma_s \le \hat{s} - T \le 0$ and $\hat{e} + \lambda_{\max}\sigma_e \ge \hat{e} + T \ge T$, so after clipping $\hat{I}_{\lambda_{\max}} = [0, T] \supseteq I^{*}$.
\end{proof}

\begin{lemma}[trajectory of the tIoU loss]
    \label{lem:nonmono}
    Fix a realization and write $g(\lambda) = |\hat{I}_{\lambda} \cap I^{*}|$, $w(\lambda) = |\hat{I}_{\lambda}|$, and $\lambda^{*} = \inf\{\lambda : g(\lambda) = |I^{*}|\}$ for the full-coverage time (finite by \cref{lem:structure}(iii)). Then:
    \begin{enumerate}
        \item[(i)] $g$ and $w$ are non-decreasing, piecewise-linear, and
              \begin{equation}
                  \ell_{\mathrm{tIoU}}(\hat{I}_{\lambda}, I^{*})
                  \;=\; 1 - \frac{g(\lambda)}{\,w(\lambda) + |I^{*}| - g(\lambda)\,};
                  \label{eq:tioutraj}
              \end{equation}
              at every $\lambda$ outside the finitely many breakpoints of $g$ and $w$,
              \begin{equation}
                  \frac{d}{d\lambda}\,\ell_{\mathrm{tIoU}} \;\le\; 0
                  \;\Longleftrightarrow\;
                  g'\,\big( w + |I^{*}| \big) \;\ge\; g\, w' .
                  \label{eq:sign}
              \end{equation}
        \item[(ii)] On $[\lambda^{*}, \lambda_{\max}]$, where $g \equiv |I^{*}|$ and $g' = 0$, the loss equals $1 - |I^{*}|/w(\lambda)$ and is non-decreasing; it increases strictly at every $\lambda$ with $w'(\lambda) > 0$, i.e.\ until both endpoints of $\hat{I}_{\lambda}$ are clipped at $\{0, T\}$.
        \item[(iii)] Consequently, $\lambda \mapsto \ell_{\mathrm{tIoU}}$ can be non-increasing on all of $[0, \lambda_{\max}]$ only if $w(\lambda^{*}) = w(\lambda_{\max})$, i.e.\ only if full coverage is first attained when the interval already spans the entire video, $\hat{I}_{\lambda^{*}} = [0, T]$. In every realization with $\hat{I}_{\lambda^{*}} \subsetneq [0, T]$, the generic case, the loss strictly increases on part of the range, so the monotonicity premise of \cref{thm:crc-supp} fails for $\ell_{\mathrm{tIoU}}$.
    \end{enumerate}
\end{lemma}

\begin{proof}
    (i) The endpoints of $\hat{I}_{\lambda}$ are piecewise-linear in $\lambda$ (linear until clipped, constant after), hence so are $w$ and the intersection length $g$; monotonicity is \cref{lem:structure}(i). By inclusion--exclusion, $|\hat{I}_{\lambda} \cup I^{*}| = w(\lambda) + |I^{*}| - g(\lambda)$, giving \cref{eq:tioutraj}. Writing $u = w + |I^{*}| - g$ and differentiating $\mathrm{tIoU} = g/u$ where both derivatives exist,
    \begin{equation}
        \big(\mathrm{tIoU}\big)' \;=\; \frac{g' u - g\,(w' - g')}{u^{2}}
        \;=\; \frac{g'\,(w + |I^{*}|) - g\, w'}{u^{2}},
    \end{equation}
    and $\ell_{\mathrm{tIoU}} = 1 - \mathrm{tIoU}$ is non-increasing exactly when this is non-negative, which is \cref{eq:sign}.

    (ii) For $\lambda \ge \lambda^{*}$, $g \equiv |I^{*}|$ by \cref{lem:structure}(ii), so \cref{eq:tioutraj} reduces to $1 - |I^{*}|/w(\lambda)$, non-decreasing in $w$; the condition in \cref{eq:sign} becomes $0 \ge |I^{*}|\, w'(\lambda)$, which fails strictly whenever $w'(\lambda) > 0$, i.e.\ while at least one endpoint is still unclipped.

    (iii) Suppose $w(\lambda^{*}) < w(\lambda_{\max})$. Since $w$ is non-decreasing and piecewise linear, $w' > 0$ on some subinterval of $(\lambda^{*}, \lambda_{\max})$, where the loss strictly increases by (ii); as $\ell_{\mathrm{tIoU}}(\lambda^{*}) < 1$ is attained earlier with a smaller-or-equal value than the supremum reached afterwards, the trajectory is not non-increasing. The contrapositive is the stated necessary condition. Monotonicity may additionally fail before $\lambda^{*}$ (for instance when the expansion falls entirely on the already-covered side, so $g' = 0$ while $w' > 0$ in \cref{eq:sign}); the necessary condition above is all the paper uses.
\end{proof}

The reading of \cref{eq:sign} is operational. Expansion lowers the tIoU loss exactly while the rate of newly captured event mass, weighted by $w + |I^{*}|$, exceeds the dilution rate $g\,w'$; once the event is fully covered, every further unit of width is pure dilution. By \cref{lem:nonmono}(iii), a loss-monotone realization requires the degenerate situation in which full coverage is only attained by the whole video, so conformal risk control is applied to $\ell_{\mathrm{rec}}$ and $\ell_{\mathrm{miss}}$ only, while $\ell_{\mathrm{tIoU}}$ is calibrated with Learn-then-Test (\cref{sec:ltt-supp}).

\subsection{Validity of Conformal Risk Control}

The calibrated parameter is
\begin{equation}
    \hat{\lambda} \;=\; \inf\Big\{ \lambda \in [0, \lambda_{\max}] :\; \tfrac{n}{n+1} \widehat{R}_n(\lambda) + \tfrac{B}{n+1} \le \alpha \Big\},
    \label{eq:scrc}
\end{equation}
with $B = 1$ an upper bound on the loss. By \cref{lem:structure}(iii) the constraint holds at $\lambda_{\max}$ whenever $\alpha \ge B/(n+1)$, so the feasible set is nonempty and $\hat{\lambda} \le \lambda_{\max}$ is well defined; we assume $\alpha \ge B/(n+1)$ throughout, which is the standard minimal-level requirement.

\begin{theorem}[validity of \cref{eq:scrc}; \citealp{CRC_2022}]
    \label{thm:crc-supp}
    Under \cref{ass:exch}, for any loss satisfying \cref{lem:structure}(ii)--(iii) and bounded by $B$,
    \begin{equation}
        \mathbb{E}\big[ L_{n+1}(\hat{\lambda}) \big] \;\le\; \alpha .
    \end{equation}
\end{theorem}

\begin{proof}
    The argument follows \citet{CRC_2022}; we spell it out for our construction. Define the oracle threshold computed on all $n+1$ samples,
    \begin{equation}
        \hat{\lambda}' = \inf\{ \lambda : \widehat{R}_{n+1}(\lambda) \le \alpha \},
    \end{equation}
    which is well defined by the same terminal argument.

    \emph{Step 1: $\hat{\lambda} \ge \hat{\lambda}'$ almost surely.} Since $L_{n+1}(\lambda) \le B$, for every $\lambda$
    \begin{equation}
        \widehat{R}_{n+1}(\lambda) = \frac{n \widehat{R}_n(\lambda) + L_{n+1}(\lambda)}{n+1}
        \le \frac{n \widehat{R}_n(\lambda) + B}{n+1},
    \end{equation}
    so every $\lambda$ feasible for \cref{eq:scrc} is feasible for the definition of $\hat{\lambda}'$; taking infima gives $\hat{\lambda}' \le \hat{\lambda}$.

    \emph{Step 2: $\widehat{R}_{n+1}(\hat{\lambda}') \le \alpha$.} Each $L_i$ is right-continuous by \cref{lem:structure}(ii), hence so is $\widehat{R}_{n+1}$; taking a sequence $\lambda_k \downarrow \hat{\lambda}'$ with $\widehat{R}_{n+1}(\lambda_k) \le \alpha$ and passing to the limit yields the claim.

    \emph{Step 3: exchangeability.} $\hat{\lambda}'$ is a symmetric function of $(Z_1, \dots, Z_{n+1})$: it depends on them only through the unordered multiset. Conditioning on the multiset $\mathcal{Z}$, the index of the test sample is uniform over the $n+1$ positions by \cref{ass:exch}, so
    \begin{equation}
        \mathbb{E}\big[ L_{n+1}(\hat{\lambda}') \,\big|\, \mathcal{Z} \big]
        = \frac{1}{n+1} \sum_{i=1}^{n+1} L_i(\hat{\lambda}')
        = \widehat{R}_{n+1}(\hat{\lambda}') \le \alpha .
    \end{equation}

    \emph{Step 4: monotonicity.} By Step~1 and \cref{lem:structure}(ii), $L_{n+1}(\hat{\lambda}) \le L_{n+1}(\hat{\lambda}')$ pointwise. Combining with Step~3 and the tower property,
    $\mathbb{E}[L_{n+1}(\hat{\lambda})] \le \mathbb{E}[L_{n+1}(\hat{\lambda}')] \le \alpha$.
\end{proof}

\subsection{Closed Form for the Miss Loss}

\begin{corollary}[split conformal prediction as a special case; cf.~\citealp{Vovk_2005}]
    \label{cor:closed}
    For $\ell_{\mathrm{miss}}$, define the per-sample score (taking the best-covered window for multi-window queries)
    \begin{equation}
        E_i = \min_{w}\, \max\big( \tfrac{\hat{s}_i - s^{*}_{w}}{\sigma_{s,i}},\; \tfrac{e^{*}_{w} - \hat{e}_i}{\sigma_{e,i}},\; 0 \big),
    \end{equation}
    the smallest expansion that fully covers the easiest ground-truth window of sample $i$. Then \cref{eq:scrc} equals the $k$-th smallest calibration score with $k = \lceil (n+1)(1-\alpha) \rceil$ (and $\lambda_{\max}$ if $k > n$), and \cref{thm:crc-supp} yields $\mathbb{P}(I^{*}_{n+1} \not\subseteq \hat{I}_{\hat{\lambda}}) \le \alpha$.
\end{corollary}

\begin{proof}
    By construction $L_i(\lambda) = \mathbf{1}\{\lambda < E_i\}$ (coverage is attained at $\lambda = E_i$ by continuity, matching the right-continuous convention of \cref{lem:structure}). Hence $n \widehat{R}_n(\lambda) = |\{ i : E_i > \lambda \}|$ and \cref{eq:scrc} reads
    \begin{align}
        \hat{\lambda} & = \inf\big\{ \lambda : |\{ i : E_i > \lambda \}| \le (n+1)\alpha - 1 \big\} \notag           \\
                      & = \inf\big\{ \lambda : |\{ i : E_i \le \lambda \}| \ge \lceil (n+1)(1-\alpha) \rceil \big\},
    \end{align}
    whose infimum is attained at the order statistic $E_{(k)}$ with $k = \lceil (n+1)(1-\alpha) \rceil$ when $k \le n$. The risk statement is \cref{thm:crc-supp} applied to the binary loss, for which the expectation is a probability.
\end{proof}

\subsection{From Omission Control to tIoU}

\begin{proposition}[bridge; \Cref{prop:bridge} of the main text]
    \label{prop:bridge-supp}
    Fix a sample and $a \in [0,1)$, $\rho \ge 1 - a$. If $\hat{I}_{\lambda}$ attains recall at least $1-a$, i.e.\ $|\hat{I}_{\lambda} \cap I^{*}| \ge (1-a)\,|I^{*}|$, and width ratio $|\hat{I}_{\lambda}| \le \rho\,|I^{*}|$, then
    \begin{equation}
        \mathrm{tIoU}(\hat{I}_{\lambda}, I^{*}) \;\ge\; \frac{1-a}{\rho + a}.
    \end{equation}
\end{proposition}

\begin{proof}
    By inclusion--exclusion,
    $|\hat{I}_{\lambda} \cup I^{*}| = |\hat{I}_{\lambda}| + |I^{*}| - |\hat{I}_{\lambda} \cap I^{*}|
        \le \rho |I^{*}| + |I^{*}| - (1-a)|I^{*}| = (\rho + a)\,|I^{*}|$.
    Therefore
    $\mathrm{tIoU} = |\hat{I}_{\lambda} \cap I^{*}| \,/\, |\hat{I}_{\lambda} \cup I^{*}|
        \ge (1-a)|I^{*}| \,/\, \big((\rho+a)|I^{*}|\big) = (1-a)/(\rho+a)$.
\end{proof}

The bound is deterministic and per-sample. Under miss control ($a = 0$) it reads $\mathrm{tIoU} \ge 1/\rho$ on every covered sample, so the observed width-ratio distribution converts a coverage guarantee into sample-wise tIoU statements without further calibration.

\subsection{Learn-then-Test for the tIoU Loss}
\label{sec:ltt-supp}

Fix a finite grid $\Lambda = \{\lambda_1, \dots, \lambda_m\}$ and a confidence level $\delta_{\mathrm{c}} \in (0,1)$. For each $\lambda_j$, associate the null hypothesis $H_j : R(\lambda_j) > \alpha$, where $R(\lambda) = \mathbb{E}[\ell_{\mathrm{tIoU}}(\hat{I}_{\lambda}, I^{*})]$, and the $p$-value
\begin{equation}
    p_j = \exp\!\big( -2n\,\big(\alpha - \widehat{R}_n(\lambda_j)\big)_{+}^{2} \big).
    \label{eq:hoeffp}
\end{equation}
The certified set is $\widehat{\Lambda} = \{ \lambda_j : p_j \le \delta_{\mathrm{c}} / m \}$, and the procedure returns $\arg\min_{\lambda \in \widehat{\Lambda}} \widehat{R}_n(\lambda)$, abstaining when $\widehat{\Lambda} = \emptyset$.

\begin{theorem}[PAC validity; \citealp{LTT_2021}]
    \label{thm:ltt-supp}
    If the calibration samples are i.i.d.\ and the loss is bounded in $[0,1]$, then
    $\mathbb{P}\big( R(\lambda) \le \alpha \;\; \forall \lambda \in \widehat{\Lambda} \big) \ge 1 - \delta_{\mathrm{c}}$.
    In particular, when the procedure does not abstain, its output $\hat{\lambda}$ satisfies $R(\hat{\lambda}) \le \alpha$ with probability at least $1 - \delta_{\mathrm{c}}$.
\end{theorem}

\begin{proof}
    \emph{Validity of \cref{eq:hoeffp}.} Under $H_j$, $R(\lambda_j) > \alpha$, so for any $t > 0$, by Hoeffding's inequality~\citep{Hoeffding_1963} for means of $[0,1]$-valued variables,
    $\mathbb{P}\big( \widehat{R}_n(\lambda_j) \le \alpha - t \big)
        \le \mathbb{P}\big( \widehat{R}_n(\lambda_j) \le R(\lambda_j) - t \big)
        \le \exp(-2nt^{2})$.
    For $u \in (0,1)$, the event $\{p_j \le u\}$ equals $\{\widehat{R}_n(\lambda_j) \le \alpha - t_u\}$ with $t_u = \sqrt{\ln(1/u)/(2n)}$, whose probability under $H_j$ is at most $\exp(-2n t_u^{2}) = u$. Hence $p_j$ is a valid $p$-value.

    \emph{Bonferroni.} The probability that any true null is rejected is at most $\sum_{j: H_j \text{ true}} \delta_{\mathrm{c}}/m \le \delta_{\mathrm{c}}$. On the complement event, every $\lambda \in \widehat{\Lambda}$ has a false null, i.e.\ $R(\lambda) \le \alpha$.
\end{proof}

\begin{remark}[the two guarantees are not comparable]
    \cref{thm:crc-supp} bounds an expectation unconditionally; \cref{thm:ltt-supp} bounds the risk on an event of probability $1-\delta_{\mathrm{c}}$ over the calibration draw. The main text always reports which guarantee a number refers to.
\end{remark}

\subsection{Group-Conditional (Mondrian) Calibration}

Let $G : Z \mapsto \{1, \dots, K_g\}$ assign each sample to one of $K_g$ groups. The proposition assumes $G$ is fixed; our instantiation estimates quantile bin edges on the calibration half, making $G$ weakly data-dependent (see the remark below). Within each group $g$, \cref{eq:scrc} is applied to the calibration subset $\{i : G(Z_i) = g\}$, giving $\hat{\lambda}_g$, and a test sample receives $\hat{\lambda}_{G(Z_{n+1})}$. This strategy generalizes the Mondrian transducer of \citet{Vovk_2005}, which partitions the nonconformity-measure space into groups and provides group-conditional validity.

\begin{proposition}[per-group validity]
    \label{prop:mondrian-supp}
    Under \cref{ass:exch}, for every group $g$ with $n_g \ge B/\alpha - 1$ calibration samples,
    $\mathbb{E}\big[ L_{n+1}(\hat{\lambda}_g) \,\big|\, G(Z_{n+1}) = g \big] \le \alpha$.
\end{proposition}

\begin{proof}
    Condition on the event $\{G(Z_{n+1}) = g\}$ and on the number $n_g$ of calibration samples in group $g$. Because $G$ is a fixed function, the samples falling in group $g$ remain exchangeable among themselves conditional on this event. \cref{thm:crc-supp} applied to these $n_g + 1$ exchangeable samples yields the bound; the sample-size condition ensures the feasibility requirement $\alpha \ge B/(n_g + 1)$.
\end{proof}

\begin{remark}[data-dependent bin edges]
    Estimating quantile bin edges on the calibration side makes $G$ weakly data-dependent. The standard remedy is to fix the edges on a separate split; we do not, because carving a third split out of a few hundred calibration queries would cost more per-bin budget than the dependence plausibly costs validity. Empirically, the multi-seed group-wise risks in the main text match the target at every group, indicating that this dependence is negligible at our sample sizes. Distribution-free \emph{pointwise} conditional validity, as opposed to group-wise, is impossible in a nontrivial sense~\citep{Barber_2021}, which is why grouping is the appropriate target.
\end{remark}

\subsection{Auxiliary Randomness and Hierarchical Data}

\begin{proposition}[sampled decodes preserve exchangeability]
    \label{prop:aux}
    Let $U_1, \dots, U_{n+1}$ be i.i.d.\ auxiliary random variables (the decoding noise of the $K$ sampled decodes), independent of $Z_1, \dots, Z_{n+1}$, and let the scales of sample $i$ be $\sigma(Z_i, U_i)$. Then the augmented samples $(Z_i, U_i)$ are exchangeable, and all results above apply unchanged.
\end{proposition}

\begin{proof}
    For any permutation $\pi$, $(Z_{\pi(i)})_i \overset{d}{=} (Z_i)_i$ by \cref{ass:exch} and $(U_{\pi(i)})_i \overset{d}{=} (U_i)_i$ by i.i.d.-ness; independence of the two collections gives joint distributional invariance. Every quantity in the analysis is a fixed function of the augmented sample, so \cref{thm:crc-supp} applies with $Z_i$ replaced by $(Z_i, U_i)$.
\end{proof}

\begin{remark}[video-level splitting]
    Queries of the same video share visual content and are statistically dependent. We therefore treat videos as the exchangeable units. Whole videos are assigned to the calibration or test side, and \cref{ass:exch} is imposed at the level of (video, query) pairs across sides. Splitting at the query level would place correlated samples on both sides, violating exchangeability because samples within a video are not conditionally independent given the video content. The multi-seed validity study in the main text confirms that risks match their targets under video-level splitting on every configuration.
\end{remark}

\subsection{Two-Sided Decoupled Calibration}

We also evaluate a decoupled construction that calibrates each boundary separately, with per-side scores $E^{s}_i = ((\hat{s}_i - s^{*}_i)/\sigma_{s,i})_{+}$ and $E^{e}_i = ((e^{*}_i - \hat{e}_i)/\sigma_{e,i})_{+}$, and sets $\hat{\lambda}_s$ and $\hat{\lambda}_e$ to the $\lceil (n+1)(1-\alpha/2) \rceil$-th smallest scores of the respective side. The quantile index satisfies $k \le n$ whenever $\alpha \ge 2/(n+1)$.

\begin{proposition}[validity of the decoupled construction]
    Under \cref{ass:exch} and $\alpha \ge 2/(n+1)$, $\mathbb{P}\big( I^{*}_{n+1} \not\subseteq [\hat{s} - \hat{\lambda}_s \sigma_s,\, \hat{e} + \hat{\lambda}_e \sigma_e] \cap [0,T] \big) \le \alpha$.
\end{proposition}

\begin{proof}
    By \cref{cor:closed} applied per side (each side is a one-dimensional coverage problem with a monotone binary loss), $\mathbb{P}(s^{*}_{n+1} < \hat{s} - \hat{\lambda}_s \sigma_s) \le \alpha/2$ and $\mathbb{P}(e^{*}_{n+1} > \hat{e} + \hat{\lambda}_e \sigma_e) \le \alpha/2$. The union bound gives the claim; no independence between the two side events is required.
\end{proof}

Empirically the decoupled variant matches but does not improve on the coupled one (\cref{tab:twosided-supp}). On four of the five configurations the side deficits are predominantly one-sided (rank correlation between $E^{s}$ and $E^{e}$ from $-0.11$ to $-0.39$), so the coupled max-score already spends the error budget on one side at a time and splitting $\alpha$ in half offsets the potential gain. The decoupled widths land within half an MNW point of the coupled ones. On QVHighlights the deficits are mildly positively correlated ($\rho = 0.15$) and there the coupled construction is strictly narrower ($0.445$ vs.\ $0.472$). In no configuration does decoupling help, which is why the main text uses the coupled scalar throughout.

\begin{table}[!htb]
    \centering
    \begin{adjustbox}{width=\linewidth}
        \begin{tabular}{l c c c c c}
            \toprule
                              & \multicolumn{2}{c}{coupled} & \multicolumn{2}{c}{decoupled} &                           \\
            \cmidrule(lr){2-3}\cmidrule(lr){4-5}
            Config.           & miss                        & MNW                           & miss & MNW  & side $\rho$ \\
            \midrule
            Charades/Qwen3.5  & .100                        & .623                          & .098 & .624 & $-.23$      \\
            ANet/Qwen3.5      & .103                        & .797                          & .102 & .801 & $-.11$      \\
            Charades/Qwen3-VL & .098                        & .641                          & .098 & .642 & $-.29$      \\
            TACoS/Qwen3.5     & .117                        & .549                          & .109 & .542 & $-.39$      \\
            QVHL/Qwen3.5      & .098                        & .445                          & .090 & .472 & $+.15$      \\
            \bottomrule
        \end{tabular}
    \end{adjustbox}
    \caption{Coupled versus decoupled calibration at $\alpha=0.1$ (miss control, cqr scale, mean over 10 video-level splits). Both control the miss rate; decoupling never yields a significantly narrower interval, and $\rho$ is the rank correlation between the two sides' deficit scores. Charades/Qwen3-VL uses the Qwen3-VL-4B backbone~\citep{Qwen3VL_2025}.}
    \label{tab:twosided-supp}
\end{table}

\section{Implementation Details}
\label{sec:impl}

\paragraph{Prompt.} All models receive the video followed by the instruction:
\begin{quote}
    \texttt{Give you a textual query: \{Q\}} \\
    \texttt{When does the described content occur in the video?} \\
    \texttt{Return the timestamp in seconds.}
\end{quote}
Timestamps are parsed with a rule-based extractor (explicit ``X to Y'' ranges take precedence; mm:ss and bare numerics are fallbacks). The greedy parse-failure rate is $0\%$ on all reported runs. An unparsable answer falls back to the full video with $\sigma_s = \sigma_e = T$, applied identically on both sides of the split. The directional scale likewise requires at least four parsed sampled decodes. With fewer, the scales fall back to $\sigma_s = \sigma_e = T$, again identically on both sides.

\paragraph{Decoding.} Videos are sampled at 2\,fps. The point prediction uses greedy decoding. The $K = 5$ uncertainty samples use temperature $1.0$ and nucleus $0.95$, at most $64$ new tokens each. The video prefix is encoded once per query and its key--value cache is shared across all decodes. Measured end to end, the pipeline costs $2.5\times$ one greedy pass on a single A100 (\cref{tab:runtime-supp}).

\paragraph{Calibration.} Scales use outer decile $\delta = 0.1$ and floor $\varepsilon = 0.02$. CRC uses the closed form of \cref{cor:closed} for $\ell_{\mathrm{miss}}$ and a grid of 801 points on $[0, 5]$ plus 300 points on $[5, 50]$ otherwise; for non-monotone losses, $\hat{\lambda}$ is the smallest grid value whose empirical risk satisfies the bound, so the discretization introduces at most one grid spacing of conservatism. LTT uses a coarse grid of 47 candidates ($31$ on $[0,3]$, $14$ on $[3.5, 10]$, plus $\{20, 50\}$) with $\delta_{\mathrm{c}} = 0.1$; the Bonferroni correction scales with the grid size, so a sparser grid is preferable when only a few $\lambda$ values are practically relevant. Mondrian calibration uses four bins by scale magnitude with edges estimated on the calibration half.

\paragraph{Runtime.} \cref{tab:runtime-supp} reports the measured per-query latency on a single A100 (Charades-STA, 50 queries, 2\,fps, at most 64 new tokens per decode, first query excluded as warm-up). The $K=5$ sampled decodes cost $2.53\times$ one greedy pass rather than $6\times$ because the video prefix, which dominates the sequence length, is encoded once and its key--value cache is shared by the greedy decode and all samples.

\begin{table}[!htb]
    \centering
    \begin{adjustbox}{width=\linewidth}
        \begin{tabular}{l c c}
            \toprule
            Method                   & latency / query & multiple     \\
            \midrule
            Greedy Decode (Baseline) & 2.43\,s         & $1.00\times$ \\
            ConfTG ($K{=}5$ samples) & 6.16\,s         & $2.53\times$ \\
            \bottomrule
        \end{tabular}
    \end{adjustbox}
    \caption{Inference cost on one A100. ConfTG adds five sampled decodes over the shared video-prefix cache; calibration itself is a one-off CPU pass over a few hundred queries.}
    \label{tab:runtime-supp}
\end{table}

\section{Additional Experimental Results}
\label{sec:addexp}

\subsection{Which Uncertainty Signals Are Usable}
\cref{tab:signals-supp} reports, for every uncertainty signal, its ability to detect point failures (AUROC for tIoU $<0.5$) across the three primary configurations, together with the empirical miss rate of a naive $\pm 2\sigma$ Gaussian interval. Single-pass signals sit near chance. Sampling-based signals are informative but, read directly as a $\pm 2\sigma$ interval, still miss the event far more often than their nominal $5\%$. This is the gap that conformal calibration closes. The verbalized-confidence row is obtained by asking the model to append a stated confidence to its answer. The stated values are degenerate on every configuration. On Charades-STA the median is $0.96$ with all $3{,}720$ samples above $0.90$ against an empirical success rate of $0.71$ (expected calibration error $0.26$), and the miscalibration is worse where the backbone is weaker (ECE $0.43$ on Charades/Qwen3-VL and $0.56$ on ActivityNet). Failure-detection AUROC stays between $0.49$ and $0.56$, at or barely above chance, so the model's self-assessment carries essentially no usable signal.

\begin{table}[!htb]
    \centering
    \begin{adjustbox}{width=\linewidth}
        \begin{tabular}{l c c c}
            \toprule
                                              & Charades & ANet    & Charades \\
            Signal (AUROC)                    & Qwen3.5  & Qwen3.5 & Qwen3-VL \\
            \midrule
            verbalized conf.\ (single pass)   & .49      & .56     & .54      \\
            max token prob.\ (single pass)    & .49      & .54     & .45      \\
            timestamp entropy (single pass)   & .64      & .63     & .59      \\
            self-consistency (sampling)       & .69      & .66     & .70      \\
            sampled spread (sampling)         & .69      & .57     & .64      \\
            \midrule
            $\pm 2\sigma$ miss (uncalibrated) & .24      & .30     & .53      \\
            \bottomrule
        \end{tabular}
    \end{adjustbox}
    \caption{Failure-detection AUROC per signal, and the miss rate of an uncalibrated $\pm 2\sigma$ interval (nominal $5\%$). Single-pass signals are near chance; sampling-based signals are informative but not trustworthy without calibration.}
    \label{tab:signals-supp}
\end{table}

\subsection{Distribution-Shift Study}
Conformal validity requires the calibration and test queries to be exchangeable. This holds when both are drawn from the same benchmark, and it is what the video-level split preserves. Across benchmarks it fails, and \cref{tab:shift-supp} quantifies the effect over every ordered pair of the three Qwen3.5 benchmarks. The degradation is graceful rather than catastrophic, and it is \emph{directional}. Calibrating on an easier benchmark and testing on a harder one under-covers (Charades $\to$ ANet $+0.05$, TACoS $\to$ ANet $+0.09$ at $\alpha{=}0.1$), while the reverse direction transfers an overly large $\hat\lambda$ and over-covers, missing less than $\alpha$ at the price of unnecessary width (ANet $\to$ TACoS misses only $0.047$). TACoS rows carry the largest in-domain variance since the benchmark has few distinct videos. Weighted conformal prediction~\citep{Tibshirani_2019} can restore validity under covariate shift by reweighting calibration scores with density ratios; it applies to our nonconformity scores unchanged, and we leave its integration to future work.

\begin{table}[!htb]
    \centering
    \begin{adjustbox}{width=\linewidth}
        \begin{tabular}{l c c c c}
            \toprule
                                    & \multicolumn{2}{c}{$\alpha=0.1$} & \multicolumn{2}{c}{$\alpha=0.2$}                        \\
            \cmidrule(lr){2-3}\cmidrule(lr){4-5}
            Calibrate $\to$ test    & miss (gap)                       & MNW                              & miss (gap)     & MNW \\
            \midrule
            Charades $\to$ Charades & .100$\pm$.010                    & .62                              & .191$\pm$.015  & .51 \\
            ANet $\to$ ANet         & .103$\pm$.006                    & .80                              & .204$\pm$.006  & .71 \\
            TACoS $\to$ TACoS       & .117$\pm$.029                    & .55                              & .215$\pm$.052  & .46 \\
            \midrule
            Charades $\to$ ANet     & .149 ($+$.046)                   & .76                              & .243 ($+$.039) & .69 \\
            Charades $\to$ TACoS    & .075 ($-$.042)                   & .63                              & .135 ($-$.080) & .54 \\
            ANet $\to$ Charades     & .066 ($-$.034)                   & .71                              & .150 ($-$.041) & .55 \\
            ANet $\to$ TACoS        & .047 ($-$.070)                   & .68                              & .104 ($-$.111) & .58 \\
            TACoS $\to$ Charades    & .142 ($+$.042)                   & .56                              & .287 ($+$.096) & .46 \\
            TACoS $\to$ ANet        & .193 ($+$.090)                   & .72                              & .312 ($+$.109) & .64 \\
            \bottomrule
        \end{tabular}
    \end{adjustbox}
    \caption{Distribution-shift matrix (miss control, cqr scale). In-domain rows are means over 10 video-level splits; cross-domain rows calibrate on the full source and test on the full target, with the gap to the target's in-domain miss rate in parentheses. Shifts toward harder benchmarks under-cover; the reverse over-covers.}
    \label{tab:shift-supp}
\end{table}

\subsection{Complete Guarantee Tables}
\cref{tab:guarantee-supp} reports the realized risk and width of both CRC-controlled losses at three risk levels on all five configurations, and \cref{tab:ltt-supp} reports the Learn-then-Test certification sweep. No realized risk exceeds its target beyond one standard deviation, and every entry matches the target within one standard deviation except QVHighlights under $\ell_{\mathrm{rec}}$ at $\alpha=0.2$, where the calibrated $\hat\lambda$ has reached its floor at zero because the point prediction alone already achieves a risk of $.169$, so the procedure cannot spend the remaining budget and returns a conservative interval. In the LTT sweep, the certified level tightens with backbone strength (QVHL and Charades certify $\mathbb{E}[\mathrm{tIoU}]$ at the most demanding levels).

\begin{table}[!htb]
    \centering
    \begin{adjustbox}{width=\linewidth}
        \begin{tabular}{l l c c c c c c}
            \toprule
                     &                        & \multicolumn{2}{c}{$\alpha=0.05$} & \multicolumn{2}{c}{$\alpha=0.1$} & \multicolumn{2}{c}{$\alpha=0.2$}                             \\
            \cmidrule(lr){3-4}\cmidrule(lr){5-6}\cmidrule(lr){7-8}
            Config.  & Loss                   & risk                              & MNW                              & risk                             & MNW & risk          & MNW \\
            \midrule
            Charades & $\ell_{\mathrm{rec}}$  & .049$\pm$.006                     & .62                              & .097$\pm$.009                    & .48 & .196$\pm$.012 & .34 \\
            Charades & $\ell_{\mathrm{miss}}$ & .049$\pm$.007                     & .75                              & .096$\pm$.010                    & .63 & .194$\pm$.015 & .52 \\
            ANet     & $\ell_{\mathrm{rec}}$  & .050$\pm$.003                     & .78                              & .100$\pm$.004                    & .69 & .199$\pm$.006 & .57 \\
            ANet     & $\ell_{\mathrm{miss}}$ & .051$\pm$.004                     & .86                              & .101$\pm$.005                    & .79 & .200$\pm$.006 & .70 \\
            Char./VL & $\ell_{\mathrm{rec}}$  & .049$\pm$.007                     & .66                              & .098$\pm$.010                    & .52 & .198$\pm$.011 & .41 \\
            Char./VL & $\ell_{\mathrm{miss}}$ & .050$\pm$.008                     & .76                              & .100$\pm$.011                    & .64 & .196$\pm$.016 & .55 \\
            TACoS    & $\ell_{\mathrm{rec}}$  & .055$\pm$.017                     & .61                              & .109$\pm$.026                    & .51 & .214$\pm$.046 & .40 \\
            TACoS    & $\ell_{\mathrm{miss}}$ & .053$\pm$.015                     & .65                              & .106$\pm$.022                    & .56 & .212$\pm$.040 & .48 \\
            QVHL     & $\ell_{\mathrm{rec}}$  & .050$\pm$.009                     & .52                              & .097$\pm$.009                    & .33 & .169$\pm$.005 & .27 \\
            QVHL     & $\ell_{\mathrm{miss}}$ & .051$\pm$.011                     & .82                              & .102$\pm$.014                    & .54 & .200$\pm$.012 & .34 \\
            \bottomrule
        \end{tabular}
    \end{adjustbox}
    \caption{Realized test risk (mean$\pm$std over 30 video-level splits) and MNW for both CRC losses at three targets (sampling-std scale; validity is identical for every scale). All Qwen3.5 backbones unless marked VL.}
    \label{tab:guarantee-supp}
\end{table}

The certification is stable across calibration splits. Over ten video-level splits the smallest certified level is identical on every split for ActivityNet ($0.60$) and Charades/Qwen3-VL ($0.50$), moves by one grid level on at most two splits for Charades-STA ($0.42$, once $0.45$) and QVHighlights ($0.40$, twice $0.42$), and on TACoS no level below $0.70$ certifies on any split, with $0.70$ itself certifying on seven of ten.

\begin{table}[!htb]
    \centering
    \begin{adjustbox}{width=\linewidth}
        \begin{tabular}{lccccc}
            \toprule
            Config.  & smallest cert.\ $\alpha$ & $\hat\lambda$ & $\mathbb{E}[\mathrm{tIoU}]\ge$ & test tIoU & MNW  \\
            \midrule
            Charades & 0.42                     & 0.30          & 0.58                           & .629      & .327 \\
            ANet     & 0.60                     & 1.30          & 0.40                           & .441      & .580 \\
            Char./VL & 0.50                     & 2.30          & 0.50                           & .566      & .444 \\
            QVHL     & 0.40                     & 0.00          & 0.60                           & .675      & .267 \\
            \bottomrule
        \end{tabular}
    \end{adjustbox}
    \caption{Learn-then-Test certification ($\delta_{\mathrm{c}}=0.1$): the most demanding tIoU-risk level that certifies on every calibration split, with the certified bound, the realized test tIoU, and the width at the returned $\hat\lambda$. Every easier level also certifies at the same $\hat\lambda$.}
    \label{tab:ltt-supp}
\end{table}

\subsection{Full Extractor Ablation}
\begin{figure}[!htb]
    \centering
    \includegraphics[width=0.98\linewidth]{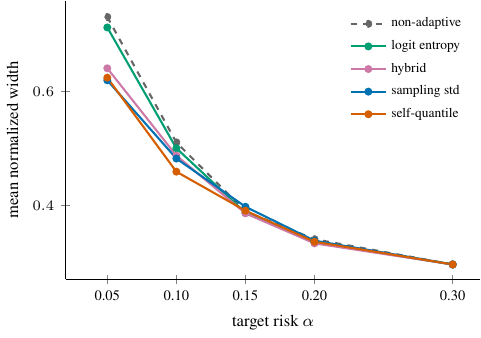}
    \caption{Efficiency frontier on Charades-STA: mean normalized width versus target $\alpha$ per scale source. The self-quantile scale stays below the non-adaptive baseline, and the gap widens as the target tightens.}
    \label{fig:frontier-supp}
\end{figure}

\cref{tab:extractor-supp} extends the main-text comparison to all five scales and three risk levels, and \cref{fig:frontier-supp} shows the resulting efficiency frontier on the primary benchmark. The realized risk at $\alpha=0.1$ lies between $0.094$ and $0.112$ for every scale on every configuration, so the width differences in the table come at identical validity. The self-quantile scale is best or statistically tied on every configuration at the headline $\alpha=0.1$, and its advantage grows as the target tightens to $\alpha=0.05$. At the loose target $\alpha=0.2$ the picture inverts on several configurations. Little expansion is needed, so a mis-scaled per-sample width costs more than it saves and the non-adaptive baseline can be narrowest. On the strongest configuration (QVHL) all scales essentially coincide, consistent with the heterogeneity account in the main text.

\begin{table}[!htb]
    \centering
    \begin{adjustbox}{width=\linewidth}
        \begin{tabular}{lccc}
            \toprule
            Scale source               & $\alpha=0.05$ & $\alpha=0.1$  & $\alpha=0.2$  \\
            \midrule
            \multicolumn{4}{l}{\emph{Charades/Qwen3.5}}                                \\
            \quad non-adaptive (fixed) & .731$\pm$.015 & .511$\pm$.013 & .340$\pm$.002 \\
            \quad logit entropy        & .713$\pm$.014 & .500$\pm$.012 & .335$\pm$.004 \\
            \quad sampling std         & .620$\pm$.013 & .482$\pm$.008 & .338$\pm$.004 \\
            \quad hybrid               & .641$\pm$.012 & .487$\pm$.008 & .333$\pm$.003 \\
            \quad self-quantile (ours) & .624$\pm$.018 & .459$\pm$.010 & .336$\pm$.004 \\
            \midrule
            \multicolumn{4}{l}{\emph{ANet/Qwen3.5}}                                    \\
            \quad non-adaptive (fixed) & .826$\pm$.005 & .700$\pm$.005 & .528$\pm$.007 \\
            \quad logit entropy        & .806$\pm$.004 & .685$\pm$.004 & .522$\pm$.005 \\
            \quad sampling std         & .783$\pm$.004 & .689$\pm$.005 & .569$\pm$.006 \\
            \quad hybrid               & .774$\pm$.005 & .682$\pm$.005 & .532$\pm$.006 \\
            \quad self-quantile (ours) & .786$\pm$.005 & .689$\pm$.005 & .566$\pm$.006 \\
            \midrule
            \multicolumn{4}{l}{\emph{Charades/Qwen3-VL}}                               \\
            \quad non-adaptive (fixed) & .761$\pm$.015 & .574$\pm$.016 & .378$\pm$.009 \\
            \quad logit entropy        & .743$\pm$.013 & .561$\pm$.013 & .375$\pm$.007 \\
            \quad sampling std         & .660$\pm$.010 & .516$\pm$.005 & .408$\pm$.003 \\
            \quad hybrid               & .657$\pm$.011 & .515$\pm$.006 & .379$\pm$.005 \\
            \quad self-quantile (ours) & .665$\pm$.016 & .505$\pm$.010 & .396$\pm$.006 \\
            \midrule
            \multicolumn{4}{l}{\emph{TACoS/Qwen3.5}}                                   \\
            \quad non-adaptive (fixed) & .809$\pm$.060 & .631$\pm$.060 & .369$\pm$.045 \\
            \quad logit entropy        & .798$\pm$.053 & .622$\pm$.059 & .359$\pm$.040 \\
            \quad sampling std         & .605$\pm$.043 & .506$\pm$.048 & .397$\pm$.069 \\
            \quad hybrid               & .654$\pm$.037 & .537$\pm$.055 & .338$\pm$.047 \\
            \quad self-quantile (ours) & .594$\pm$.056 & .486$\pm$.065 & .385$\pm$.072 \\
            \midrule
            \multicolumn{4}{l}{\emph{QVHL/Qwen3.5}}                                    \\
            \quad non-adaptive (fixed) & .456$\pm$.019 & .325$\pm$.008 & .276$\pm$.005 \\
            \quad logit entropy        & .445$\pm$.017 & .321$\pm$.007 & .276$\pm$.005 \\
            \quad sampling std         & .529$\pm$.037 & .329$\pm$.007 & .276$\pm$.005 \\
            \quad hybrid               & .481$\pm$.023 & .325$\pm$.008 & .276$\pm$.005 \\
            \quad self-quantile (ours) & .467$\pm$.020 & .325$\pm$.008 & .276$\pm$.005 \\
            \bottomrule
        \end{tabular}
    \end{adjustbox}
    \caption{MNW (mean$\pm$std over 10 video-level splits) for every scale source and three expected-recall targets, all under identical guarantees.}
    \label{tab:extractor-supp}
\end{table}

\subsection{What Sizes the Adaptive Saving}
The main text attributes the adaptive saving to per-query heterogeneity. Here we measure it directly rather than infer it from the saving. \cref{tab:hetero-supp} reports, per configuration, the dispersion (coefficient of variation) of the \emph{true} per-query expansion requirement, the normalized deficit $\max(\hat{s}-s^{*},\, e^{*}-\hat{e},\, 0)/T$; the dispersion of the self-quantile scale; and the rank correlation $\rho$ between scale and true error. Neither dispersion alone predicts the saving. QVHighlights has the most dispersed deficits but a flat, saturated scale ($\mathrm{CV}=0.09$, so nothing is transmitted), and ActivityNet has a dispersed scale with the weakest alignment. The product of deficit dispersion and rank alignment recovers the exact ordering of all five configurations. Modest rank correlation suffices when dispersion is large, which is why Charades-STA saves $10.1\%$ at $\rho=0.16$.

\begin{table}[!htb]
    \centering
    \begin{adjustbox}{width=\linewidth}
        \begin{tabular}{l c c c c c}
            \toprule
            Config.  & deficit CV & scale CV & $\rho$ & CV$\cdot\rho$ & saving \\
            \midrule
            QVHL     & 2.78       & 0.09     & .01    & .03           & 0.1\%  \\
            ANet     & 1.32       & 1.38     & .17    & .22           & 1.6\%  \\
            Charades & 1.70       & 1.00     & .16    & .27           & 10.1\% \\
            Char./VL & 1.24       & 1.21     & .24    & .30           & 12.1\% \\
            TACoS    & 1.52       & 1.23     & .29    & .44           & 22.9\% \\
            \bottomrule
        \end{tabular}
    \end{adjustbox}
    \caption{What sizes the adaptive saving: dispersion (CV) of the true per-query deficit, dispersion of the self-quantile scale, and the scale--error rank correlation $\rho$, ordered by the product of deficit dispersion and $\rho$. The ordering matches the saving of \cref{tab:extractor-supp} exactly; neither ingredient alone does.}
    \label{tab:hetero-supp}
\end{table}

\subsection{Scale-Informativeness Controls}
\cref{tab:hetero-supp} is observational, since the five configurations differ in more than dispersion and alignment. The following controls manipulate the alignment directly while holding the scale's marginal distribution fixed. The \emph{permuted} control redistributes the duration-normalized scale pairs $(\sigma_{\mathrm{s}}/T,\sigma_{\mathrm{e}}/T)$ across samples by a uniform random permutation, drawn afresh for each split seed; dispersion, and hence the scale CV of \cref{tab:hetero-supp}, is preserved exactly, while the rank alignment with the true deficit (the quantity the expansion must cover) drops to zero. The \emph{anti-aligned} control assigns the largest scale pairs to the queries with the smallest true deficits. It reads the labels of every sample, so it serves as an oracle worst-case diagnostic rather than a deployable configuration. In both cases the pairing between samples and reassigned scales is fixed before the calibration/test split and independently of it, so calibration and test samples remain exchangeable and \cref{thm:crc-supp} applies unchanged.

\cref{tab:controls-supp} evaluates both controls under the protocol of \cref{tab:extractor-supp}. The realized risk stays within one split standard deviation of the target on every configuration and under every treatment, including the oracle adversarial one. Validity is empirically invariant to the informativeness of the scale, which affects only the width. The width column shows that misallocated heterogeneity is actively harmful. The permuted scale costs $5$--$8\%$ more than uniform inflation on the four configurations whose scale has dispersion to misallocate, confirming that the adaptive saving of the self-quantile is attributable to its alignment alone; the anti-aligned assignment widens the gap to $17$--$33\%$. QVHighlights realizes the boundary case predicted by the two-ingredient account. With a scale CV of $0.09$ there is nothing to misallocate, all four treatments coincide to three decimals, and the anti-aligned $\rho$ only reaches $-0.16$ because a near-constant scale admits no informative ranking.

\begin{table}[!htb]
    \centering
    \begin{adjustbox}{width=\linewidth}
        \begin{tabular}{l c c c c c c}
            \toprule
                     & \multicolumn{4}{c}{MNW} &       &                                                                                  \\
            \cmidrule(lr){2-5}
            Config.  & self-q.                 & fixed & permuted & anti & risk (range) & $\rho_{\mathrm{perm}}\,/\,\rho_{\mathrm{anti}}$ \\
            \midrule
            QVHL     & .325                    & .325  & .325     & .325 & .094         & $.01\,/\,-.16$                                  \\
            ANet     & .689                    & .700  & .749     & .819 & .098--.101   & $-.01\,/\,-.98$                                 \\
            Charades & .459                    & .511  & .550     & .673 & .098--.101   & $.00\,/\,-.99$                                  \\
            Char./VL & .505                    & .574  & .603     & .709 & .099--.102   & $.00\,/\,-.99$                                  \\
            TACoS    & .486                    & .631  & .667     & .840 & .096--.112   & $.00\,/\,-.99$                                  \\
            \bottomrule
        \end{tabular}
    \end{adjustbox}
    \caption{Scale-informativeness controls at $\alpha=0.1$ (expected recall, mean over 10 splits). Both controls keep the marginal scale distribution of the self-quantile and change only its assignment to samples. The realized-risk range spans all four treatments; the last column verifies the manipulation (rank alignment with the true deficit under permutation and anti-alignment).}
    \label{tab:controls-supp}
\end{table}

\subsection{Trained Quantile-Regressor Baseline}
The standard CQR route~\citep{CQR_2019} trains a quantile model on held-out data. \cref{tab:trainedqr-supp} benchmarks it under the identical guarantee. A gradient-boosted quantile regressor (0.9 quantile, 200 trees of depth 3) predicts each side's normalized deficit, trained on half of the calibration videos with $\lambda$ calibrated on the other half, since training and calibrating on the same data would break exchangeability. Two feature sets test whether single-pass or sampling-based information is the bottleneck. \emph{Single-pass} includes duration, query length, prediction geometry, and greedy logit statistics. \emph{Full} adds the $K$-sample statistics. For a fair budget comparison the self-quantile is also calibrated on the same reduced half. Training on single-pass features loses to the training-free self-quantile on four of five configurations. Adding the sample statistics closes most of the gap but never overtakes, so once the sampled decodes are available, training adds no information. The exception is QVHighlights, where the sampled spread saturates at the video length (mean normalized scale $0.99$; cf.\ \cref{tab:signals-supp}) and the trained regressor, free of that saturation, is narrower than every sampling-based scale.

\begin{table}[!htb]
    \centering
    \begin{adjustbox}{width=\linewidth}
        \begin{tabular}{l c c c c c}
            \toprule
            Scale                    & QVHL & ANet & Charades & Char./VL & TACoS \\
            \midrule
            trained QR (single-pass) & .305 & .708 & .499     & .534     & .518  \\
            trained QR (full)        & .305 & .687 & .474     & .510     & .490  \\
            self-quantile (half)     & .327 & .690 & .456     & .502     & .478  \\
            self-quantile (full)     & .325 & .689 & .459     & .505     & .486  \\
            non-adaptive (fixed)     & .325 & .700 & .511     & .574     & .631  \\
            \bottomrule
        \end{tabular}
    \end{adjustbox}
    \caption{MNW at $\alpha=0.1$ (expected recall, mean over 10 splits) for the trained quantile-regressor baselines against the training-free self-quantile calibrated on the reduced half (\emph{half}) and on the full calibration set. Realized risk is $0.09$--$0.12$ for every row.}
    \label{tab:trainedqr-supp}
\end{table}

\subsection{Cost Ablations}
\cref{tab:ablation-supp} varies the two cost parameters of the pipeline on the three primary configurations. Halving the decodes from $K{=}10$ to $K{=}5$ costs at most $1.5$ MNW points, and even $K{=}3$ stays within $2.9$. Calibration-set size reaches full-data width from about $50$ videos (under $200$ queries). The realized risk stays on target ($0.09$--$0.12$) at every size, only its variance shrinking with more data.

\begin{table}[!htb]
    \centering
    \begin{adjustbox}{width=\linewidth}
        \begin{tabular}{l c c c@{\hskip 8pt} c c c c}
            \toprule
                     & \multicolumn{3}{c}{sampling budget $K$} & \multicolumn{4}{c}{calibration videos}                                    \\
            \cmidrule(lr){2-4}\cmidrule(lr){5-8}
            Config.  & 3                                       & 5                                      & 10   & 50   & 100  & 200  & all  \\
            \midrule
            Charades & .481                                    & .458                                   & .452 & .440 & .469 & .454 & .452 \\
            ANet     & .697                                    & .682                                   & .670 & .680 & .685 & .690 & .685 \\
            Char./VL & .524                                    & .505                                   & .505 & .487 & .523 & .511 & .505 \\
            \bottomrule
        \end{tabular}
    \end{adjustbox}
    \caption{Cost ablations: best-adaptive MNW at $\alpha{=}0.1$ as the sampling budget and the calibration-set size vary.}
    \label{tab:ablation-supp}
\end{table}

\subsection{Per-Group Calibration Tables}
\cref{tab:mondrian-supp} reports the per-quartile miss rates behind the main-text Mondrian figure on the three primary configurations. Marginal calibration consistently over-covers the uncertain quartile and under-covers the confident one. Mondrian calibration restores the target in every bin.

\begin{table}[!htb]
    \centering
    \begin{adjustbox}{width=\linewidth}
        \begin{tabular}{l l c c c c}
            \toprule
            Config.  & Calibration & Q1 (conf.)    & Q2            & Q3            & Q4 (unc.)     \\
            \midrule
            Charades & marginal    & .158$\pm$.014 & .130$\pm$.013 & .071$\pm$.009 & .029$\pm$.007 \\
            Charades & Mondrian    & .101$\pm$.019 & .099$\pm$.022 & .103$\pm$.017 & .086$\pm$.013 \\
            ANet     & marginal    & .263$\pm$.011 & .128$\pm$.008 & .013$\pm$.002 & .000$\pm$.000 \\
            ANet     & Mondrian    & .102$\pm$.009 & .101$\pm$.008 & .103$\pm$.012 & .103$\pm$.012 \\
            Char./VL & marginal    & .146$\pm$.018 & .176$\pm$.020 & .085$\pm$.005 & .009$\pm$.003 \\
            Char./VL & Mondrian    & .102$\pm$.023 & .103$\pm$.017 & .101$\pm$.013 & .098$\pm$.019 \\
            \bottomrule
        \end{tabular}
    \end{adjustbox}
    \caption{Miss rate per scale-magnitude quartile under marginal and Mondrian calibration ($\alpha=0.1$, mean$\pm$std over 10 splits). Q1 groups the most confident (smallest-scale) queries.}
    \label{tab:mondrian-supp}
\end{table}

\begin{figure*}[!t]
    \centering
    \includegraphics[width=0.95\linewidth]{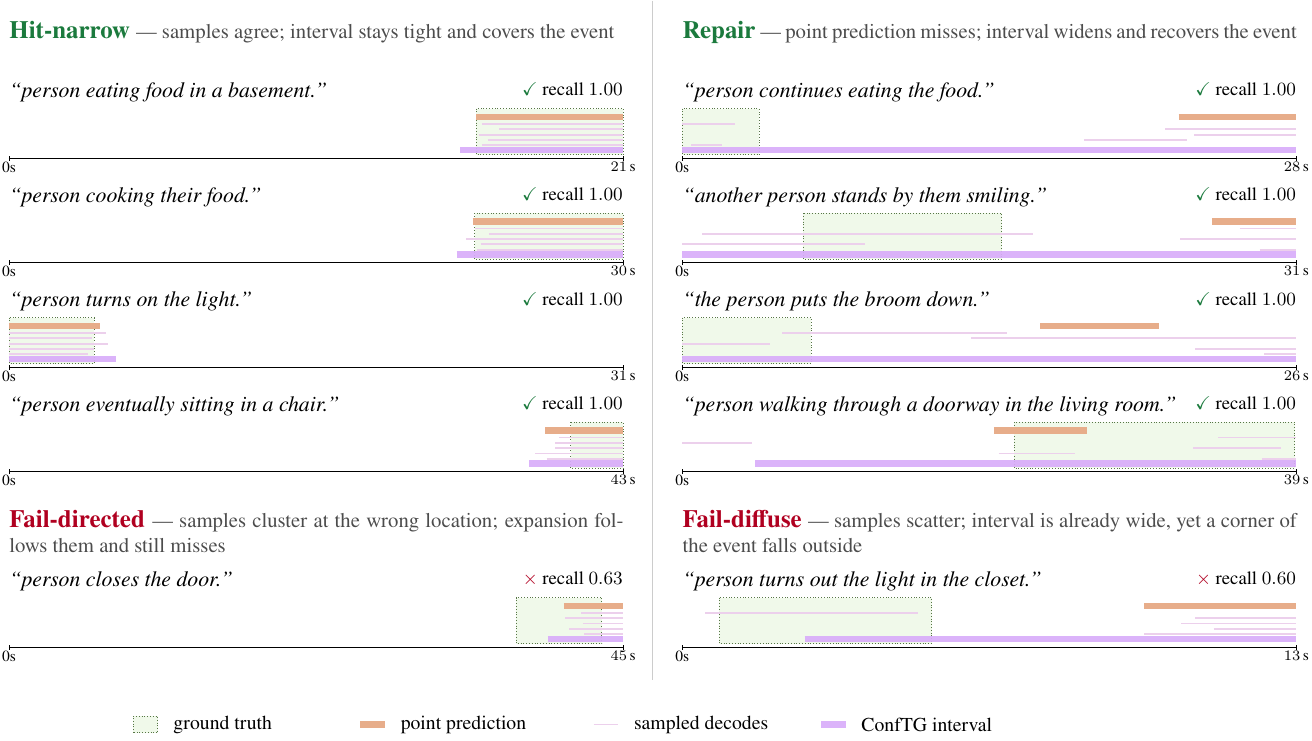}
    \caption{Test-side examples on Charades-STA ($\alpha=0.1$, cqr scale), paired by scale regime rather than by outcome (mechanism and root cause are discussed in the text above). \emph{Left}: four hit-narrow examples above one fail-directed example, the two narrow-scale stories. \emph{Right}: four repair examples above one fail-diffuse example, the two wide-scale stories. Green shading is the ground-truth moment, orange the point prediction, pink the five sampled decodes, purple the calibrated interval; recall is the fraction of the ground-truth moment covered by the interval.}
    \label{fig:qualfail-supp}
\end{figure*}

\subsection{Qualitative Analysis of Residual Failures}
The guarantee leaves a residual risk of $\alpha$, and \cref{fig:qualfail-supp} shows what that looks like on Charades-STA, arranged so that each column pairs a success mechanism with the residual-failure shape that shares its scale regime. The left column collects the two \emph{narrow-scale} stories, namely four \emph{hit-narrow} queries, where the sampled decodes agree and the calibrated interval stays tight regardless of how accurate the raw point prediction already was (point IoU ranges from $0.67$ to $1.00$ across the four), sitting directly above the single \emph{fail-directed} residual case, where the samples agree just as tightly but on the wrong location. The right column collects the two \emph{wide-scale} stories, namely four \emph{repair} queries, where the point prediction misses outright (point IoU $0$ on three of the four, $0.24$ on the fourth) but the sampled decodes disagree, so the resulting wide interval still recovers the event, sitting above the single \emph{fail-diffuse} residual case, where the samples disagree just as much but the widened interval still leaves a corner of the event uncovered. All eight effectiveness examples reach full recall regardless of how accurate the raw point prediction was, which is the qualitative counterpart of the coverage guarantee in \cref{thm:crc-supp}; the two residual cases are deliberately limited to one example each, since \cref{tab:mondrian-supp} already gives the full quantitative picture of where misses concentrate, and a larger failure gallery would not change the mechanism, only the count. In the \emph{fail-directed} shape the sampled decodes cluster tightly at the wrong location, the scale is small, and the expansion follows the samples away from the event. In the \emph{fail-diffuse} shape the samples scatter and the interval is already wide, yet a corner of the event still falls outside. The fail-directed shape dominates in the full test set, which is consistent with the signal analysis, as misses concentrate in confident, narrow predictions, which is why interval width cannot serve as an abstention signal and why the Mondrian repair targets the most confident bin.

\enlargethispage{-8\baselineskip}
Both failure shapes trace back to the frozen grounder's own semantic parsing rather than to the calibration procedure. A fail-directed miss arises when the query is referentially ambiguous given the video content, for instance when a similar action recurs more than once and the decoded samples consistently lock onto the same wrong instance; because every sampled decode agrees, the self-quantile scale correctly reports low uncertainty, and no post-hoc rescaling can recover information the sampling distribution never carried in the first place. A fail-diffuse miss arises when the video instead offers several plausible matches for the query, so decoding disperses across them and the resulting interval, already close to the duration ceiling, still cannot enclose every candidate. Both patterns are upstream perception and language-grounding limitations of the backbone rather than a symptom of miscalibration, consistent with the capability sweep in the main text where stronger backbones yield a narrower guaranteed width. \cref{thm:crc-supp} bounds only the \emph{average} miss rate over the query distribution, so a residual $\alpha$-fraction of genuinely hard queries is expected by construction, and the realized risk in \cref{tab:guarantee-supp} confirms this fraction lands on target rather than exceeding it.

\end{document}